\pdfoutput=1

\documentclass[11pt]{article}
\usepackage[preprint]{acl}

\usepackage{times}
\usepackage{latexsym}
\usepackage{amsmath}
\usepackage{amssymb}
\usepackage{enumerate}
\usepackage{microtype}
\usepackage{multirow}
\usepackage{graphicx}
\usepackage{xcolor}
\usepackage{hyperref}
\usepackage{url}
\usepackage{xspace}
\usepackage{algorithm}
\usepackage{algpseudocode}
\algrenewcommand\algorithmicrequire{\textbf{Input:}}
\algrenewcommand\algorithmicensure{\textbf{Output:}}
\usepackage{tikz}
\usetikzlibrary{arrows.meta, positioning, fit, backgrounds, calc, shapes.geometric}
\usepackage[T1]{fontenc}
\usepackage[utf8]{inputenc}
\usepackage{inconsolata}
\usepackage{subcaption}
\usepackage{booktabs}

\newcommand{\ourmeth}{\textsc{WebGraph}\xspace}
\newcommand{\webweave}{WebGraph\xspace}
\newcommand{\citeweave}{\textsc{CiteGraph}\xspace}
\newcommand{\longpack}{LongPack\xspace}
\newcommand{\icp}{ICP\xspace}

\newcommand{\refrnd}{Ref-RND\xspace}
\newcommand{\refcos}{Ref-Cos\xspace}
\newcommand{\refmlp}{Ref-MLP\xspace}
\newcommand{\retrcos}{Retr-Cos\xspace}
\newcommand{\retrmlp}{Retr-MLP\xspace}
\newcommand{\hybdfs}{Hybrid-DFS\xspace}
\newcommand{\hybbfs}{Hybrid-BFS\xspace}
\newcommand{\citernd}{Cite-RND\xspace}
\newcommand{\citecos}{Cite-Cos\xspace}
\newcommand{\citedfs}{Cite-Hybrid-DFS\xspace}
\newcommand{\citebfs}{Cite-Hybrid-BFS\xspace}

\title{Weaving the Web at Scale: A Data Probing Study on Document Relations for Long-Context and Beyond}

\author{\textbf{Hamed Bonab \quad Sanket Lokegaonkar \quad Colin Lockard \quad Nasser Zalmout}\\
        \textbf{Besnik Fetahu \quad Jianshu Chen \quad Binxuan Huang \quad Qingyu Yin \quad Bing Yin}\\
        \normalfont Amazon Stores Foundational AI\\
        }
\hypersetup{
  pdftitle={Weaving the Web at Scale: A Data Probing Study on Document Relations for Long-Context and Beyond},
  pdfauthor={Hamed Bonab, Sanket Lokegaonkar, Colin Lockard, Nasser Zalmout, Besnik Fetahu, Jianshu Chen, Binxuan Huang, Qingyu Yin, Bing Yin}
}

\begin{document}
\maketitle

\begin{abstract}
Documents can be connected by authored references, such as hyperlinks and
citations, or by shared content. Both kinds of connection have been used to
build training sequences, but most studies examine them separately, leaving
their relative value at scale unclear. We construct our \webweave from 593M quality-filtered, deduplicated web documents and their 8.7B in-corpus hyperlink occurrences, then compare it with a dense retrieval graph over the same document collection. An LLM judge with an overlap-aware rubric finds that most hyperlinks are semantic, yet only half of linked pairs offer genuinely complementary context--the rest add little or nothing. Retrieval neighbors fail in the opposite way. They are relevant but often near-duplicates, with 37\% of top-3 pairs judged high-overlap. To separate \textit{relevance} from \textit{added information} at corpus scale, we train an edge scorer
on the judge's labels, reducing the share of high-overlap retrieval pairs
to 14\%. Our 128K annealing experiments suggest that mixing the two relation
types gives the broadest gains. With path ordering, the mixed graph beats
the best single-source result on each of the three 128K measures (RAG, ICL,
and RULER) by 1.2--4.7 points. Across the two orderings we test, the mixed
graph raises MMLU by 5.5--7.1 points over the unstitched baseline, against
at most 2.4 points for either source alone.
\end{abstract}

\section{Introduction}
\label{sec:introduction}

Long-context language models are increasingly asked to plan over long agent trajectories, answer from retrieved collections, and learn from many in-context examples. Positional-encoding methods make long inputs possible~\cite{su2024roformer,peng2023yarn,positioninterp}, but the training signal needed to use them comes from data, and pretraining corpora are dominated by short documents. The usual remedy, bin-packing unrelated documents until a sequence budget is full, provides no reason for a model to attend across document boundaries. Native long documents and repository-level code help~\cite{xiong2023effective,fu2024data,gao2024prolong}, but they cover a small part of the mixture.

An alternative is to build long sequences from related short documents. In-Context Pretraining (\icp) links documents by dense retrieval and orders them along a greedy path through the resulting graph~\cite{shi2023context}; SPLICE and related work reach similar conclusions with structured packing~\cite{splice,composition2024}. \longpack instead follows hyperlinks from seed pages to assemble long documents~\cite{zhuang2025scaling}. These results settle that related-document sequences are better than random ones. They leave open how the relations should be chosen, and how construction should be organized over an entire corpus rather than a sample of seeds. Retrieval edges are available for every document but favor near-duplicates; hyperlinks and citations are authored by people and encode intent, but many are navigational, and they are missing for whole domains.

We recover hyperlinks from the Common Crawl HTML underlying our filtered DCLM corpus~\cite{dclm}. Matching both ends of each link to a retained document yields \ourmeth, a graph over 593M documents (Section~\ref{subsec:refer_graph}). To extend the types of connections beyond hyperlink, we also study citations in a smaller, separate experiment on scientific papers from arXiv.

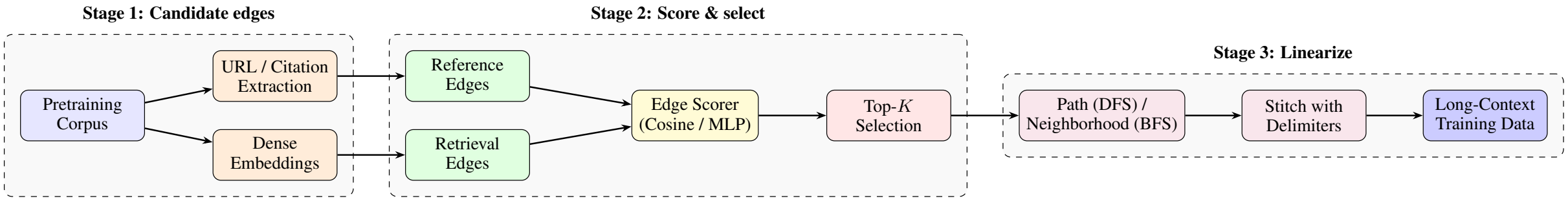
\begin{figure*}[t]
\centering
\resizebox{\textwidth}{!}{%
\begin{tikzpicture}[
  node distance=0.6cm and 0.8cm,
  box/.style={draw, rounded corners, minimum height=0.9cm, minimum width=2.2cm,
              align=center, font=\small},
  stage/.style={draw, dashed, rounded corners=4pt, inner sep=8pt, fill=gray!5},
  arr/.style={-{Stealth[length=5pt]}, thick},
  stagelabel/.style={font=\footnotesize\bfseries}
]
\node[box, fill=blue!10] (corpus) {Pretraining\\Corpus};
\node[box, fill=orange!15, right=1.2cm of corpus, yshift= 0.7cm] (url) {URL / Citation\\Extraction};
\node[box, fill=orange!15, right=1.2cm of corpus, yshift=-0.7cm] (embed) {Dense\\Embeddings};
\draw[arr] (corpus) -- (url);
\draw[arr] (corpus) -- (embed);
\node[box, fill=green!12, right=1.2cm of url]   (webgraph) {Reference\\Edges};
\node[box, fill=green!12, right=1.2cm of embed] (knn)      {Retrieval\\Edges};
\draw[arr] (url)   -- (webgraph);
\draw[arr] (embed) -- (knn);
\node[box, fill=yellow!20, right=1.8cm of webgraph, yshift=-0.7cm] (scorer) {Edge Scorer\\(Cosine / MLP)};
\draw[arr] (webgraph) -- (scorer);
\draw[arr] (knn)      -- (scorer);
\node[box, fill=red!10, right=1.2cm of scorer] (select) {Top-$K$\\Selection};
\draw[arr] (scorer) -- (select);
\node[box, fill=purple!10, right=1.2cm of select]   (traverse) {Path (DFS) /\\Neighborhood (BFS)};
\node[box, fill=purple!10, right=1.0cm of traverse] (stitch)   {Stitch with\\Delimiters};
\node[box, fill=blue!20,   right=1.0cm of stitch]   (output)   {Long-Context\\Training Data};
\draw[arr] (select)   -- (traverse);
\draw[arr] (traverse) -- (stitch);
\draw[arr] (stitch)   -- (output);
\begin{scope}[on background layer]
  \node[stage, fit=(corpus)(url)(embed)]              (s1) {};
  \node[stage, fit=(webgraph)(knn)(scorer)(select)]   (s2) {};
  \node[stage, fit=(traverse)(stitch)(output)]        (s3) {};
\end{scope}
\node[stagelabel, above=2pt] at (s1.north) {Stage 1: Candidate edges};
\node[stagelabel, above=2pt] at (s2.north) {Stage 2: Score \& select};
\node[stagelabel, above=2pt] at (s3.north) {Stage 3: Linearize};
\end{tikzpicture}
}%
\caption{Stage~1 produces candidate edges from references (hyperlinks, citations), from dense retrieval, or from both. Stage~2 scores candidates by cosine similarity or with a trained MLP and keeps the top-$K$ per document ($K{=}3$ in the pair-level evaluation). Stage~3 linearizes the selected graph with a single-visit path tour (DFS) or neighborhood tour (BFS) and joins documents with a text delimiter.}
\label{fig:pipeline}
\end{figure*}

Inspired by the existing studies, we design a three-stage document construction pipeline (see Figure~\ref{fig:pipeline}). We consider the scale of the web in our graph operations with a high priority as many of existing solutions can be challenging to scale. For example repetitions controlling during data sampling  is not clear for some solutions as starting from a set of seed documents and following their references might create overly repeated content--thus reducing effectiveness of such content and severe overfitting concerns. Our Stage 1 produces candidate edges from references (hyperlinks or citations), from a dense retrieval index, or from both. Stage 2 selects up to K neighbors per document, either by cosine similarity or by a small MLP trained on LLM-labeled pairs to distinguish pairs that add information from pairs that repeat it. Stage 3 linearizes the selected graph with a single-visit tour, either a greedy path tour (DFS), which is the greedy maximum-TSP heuristic of \icp applied to our graph, or a breadth-first neighborhood tour (BFS). Every stage is bounded per document, and traversal runs in parallel over graph partitions so the pipeline can scale as the graph grows. With each of these stages, we study the most scalable solutions possible to provide empirical evidences and measure the impact of such decisions.

For our experiments we focus on our \webweave and evaluate different ablations of training data by designing annealing experiments with context extension from 32K to 128K tokens for Mistral-7B, followed by transfer to Qwen3-4B and Qwen3-30B-A3B, with a parallel study on an arXiv citation graph. Our findings are as follows:

\begin{itemize}\setlength\itemsep{0pt}

\item Hyperlinks are informative but noisy: LLM annotation of $\sim$150k DCLM link pairs labels 63\% as semantic, and only half score as complementary or better on a 0--5 rubric; on a 300-pair audit the judge matches a three-annotator majority 81\% of the time. Selection is therefore necessary, and a learned scorer selects better than cosine similarity, most visibly on retrieval candidates, where it cuts the share of high-overlap pairs from 36.8\% to 13.7\%.

\item Reference and retrieval edges are complementary. Under the same scorer, retrieval edges help knowledge and reasoning aggregates, while reference edges help RULER at both lengths and 32K RAG. Pooling them yields the broadest gains: hybrid path-tour data improves all six long-context measures over the baseline on Mistral-7B and on both Qwen3 models, with 128K RAG improving by 8.7 points on Mistral-7B and 7.2 points on Qwen3-30B-A3B, and it is the only Mistral-7B run that beats every single-source run on all three 128K measures.

\item Linearization matters and interacts with context length. On the same hybrid graph, path tours are ahead at 128K on every model we test, though the smallest of those margins (0.8 points) is within the noise we can resolve, while neighborhood tours are competitive or stronger at 32K and on short-context aggregates.

\end{itemize}

Positional-loss profiles of the constructed hybrid sequences move toward those of native long documents, which is consistent with, but does not by itself establish, the presence of useful long-range context; our comparisons also measure the construction recipe as a whole, in which stitching lengthens sequences-- see this and other limitations in Section~\ref{par:per_token_loss} and the \hyperref[sec:limitations]{Limitations}.

\section{Related Work}
\label{sec:related_work}

\paragraph{Retrieval-Based Packing for Pretraining-Scale Corpora.}
How pretraining examples are composed shapes what a model can learn from them~\cite{inductive}. \icp casts corpus ordering as a maximum traveling-salesman problem over a retrieval graph at a web corpus~\cite{shi2023context}. Similarly, SPLICE builds small-scale structured contexts by lexical or dense retrieval~\cite{splice}; \citet{composition2024} study sequence composition together with attention masking; \citet{packing} examine how packing affects latent multi-hop reasoning. QUEST argues that KNN-based solutions sacrifice on diversity and coherence and proposes to generate queries from documents and group text around these queries~\cite{quest}. Re$^3$Syn estimates dependencies among retrieved documents before ordering them~\cite{re3syn}, NExtLong interleaves distractors to lengthen dependencies~\cite{nextlong}, and UtK splits and interleaves text~\cite{utk}. We adopt \icp's single-visit tour formulation and its greedy path heuristic, and add a breadth-first alternative. Other than \icp, these approaches operate at a smaller data-preparation scale sufficient only for long-context extension.  

\paragraph{Hyperlinks as Supervision.}
Links have long served as signal for topic models, retrieval pretraining, and language-model pretraining~\cite{birds,hyperlinkharp,hyperlinkphp,yasunaga2022linkbert}; DRAGON combines text with entity graphs under a joint objective~\cite{dragon}. \longpack is the closest prior work: it expands 5M root pages by one hop against a 968M-document RefinedWeb lookup corpus and prepends linked content to each root~\cite{zhuang2025scaling}. We differ in building a complete graph over the training corpus before any sequence is formed, so that coverage and reuse are controlled globally and the same graph can be scored and traversed in different ways. Web-scale hyperlink graphs also exist at the crawl level~\cite{webdatacommons}; ours is aligned with cleaned pretraining documents rather than raw crawl pages, which is what makes it directly usable for data construction. 
Similar structure appears beyond the Web, such as in bibliographic citations between papers and in imports between code repositories and libraries; we report a brief study of the citation case.

\paragraph{Long-Context Data Quality and Synthesis.} 
Long-context recipes stress the composition of the mixture as much as its length~\cite{xiong2023effective,fu2024data,gao2024prolong}, and deduplication and diversification are crucial for data quality~\cite{d42023}. One line of work asks which contexts are worth keeping: LongFilter measures how much a distant context contributes to prediction~\cite{longfilter}, and EntropyLong selects supplements by predictive uncertainty~\cite{entropy}. A second line generates the data instead of selecting it: Synthetic Bootstrapped Pretraining synthesizes new pretraining documents from related ones~\cite{yang2025synthetic}. DocTalk builds a graph from references between Wikipedia articles and uses their content to generate multi-turn, multi-topic dialogues for pretraining~\cite{lee-etal-2025-doctalk}. The same holds even after training, where deep-research agents organize retrieved evidence into a citation-grounded outline~\cite{li2025webweaverstructuringwebscaleevidence,chen2026incrementalopenendeddeepresearch,yao2026oresearcheropenendeddeep}. What these settings share is a dependence on \emph{relatedness}: a synthesizer, an annealing or context-extension mixture, and an agent trained by continual pretraining are only as good as the grounded context they condition on-- the core problem we study here.

\section{Building and Linearizing the Graph}
\label{sec:method}

We represent a corpus as a directed graph $G=(V,E)$ whose nodes are documents and whose edges are candidate connections. Section~\ref{subsec:refer_graph} describes the reference graph we recover; Section~\ref{subsec:semantic_graph} the retrieval graph and the learned edge scorer; Section~\ref{subsec:hybrid_graph} their combination; and Section~\ref{subsec:traversal} how the selected graph is turned into training sequences.

\subsection{Reference graph at web scale}
\label{subsec:refer_graph}

\paragraph{Construction.}
DCLM\footnote{DCLM's published preprocessing uses a curated domain blocklist
and URL-pattern filters. For our subset, we apply additional domain
filtering and screen for email addresses, phone numbers, IP addresses,
and other personal identifiers. We remove exact duplicate documents and
deduplicate by normalized URL. Our graph uses 593 million documents,
about 20\% of 3.02 billion documents in the source collection.} is derived from Common Crawl (CC) and has already passed through text cleaning and deduplication, but it retains only the text and the source URL of each page. For every CC dump represented in DCLM we re-read the crawled HTML and extract the outgoing hyperlinks of each page. Source and target URLs are normalized with a small set of heuristic rules chosen to maximize the match rate on a random sample of pages (Appendix~\ref{app:resource}). An edge $(u,v)$ is kept if and only if both endpoints are documents in the pool. Dropping external targets is deliberate: the graph connects documents that already satisfy the corpus's quality and deduplication filters, so using it never introduces text that has not been filtered. \webweave contains 593M documents and 8.7B in-corpus hyperlink occurrences, or about 14.7 outgoing occurrences per document.



\paragraph{Hyperlink types and their value.}
We annotated roughly 150k randomly sampled DCLM link pairs with
Qwen3-32B~\cite{qwen3} as the judge. Most links are semantic, that is
topical or conceptual (63.1\%), followed by navigational links that
reflect site structure (26.8\%); the remainder is spread over
equivalence, authority, social, and commercial types
(Appendix~\ref{app:link_annotation}). We also scored the same pairs for
\emph{significance} on a 0--5 rubric that first rates content overlap
(D1), information added by reading both documents (D2), and structural
dependency (D3), then assigns a final score in which 3 or above means
the pair is complementary or better (Appendix~\ref{app:significance}).
Under this rubric 49.5\% of raw hyperlink pairs score $\ge 3$. Hyperlinks therefore carry real signal, but roughly half of the candidates are of low value, which motivates a selection step.

\paragraph{\citeweave.}
For scientific text we build \citeweave over arXiv from CrossRef citation metadata, treating each citation as a reference edge. Coverage is incomplete, roughly $39$\%, since many papers lack Crossref-matched references; Section~\ref{subsec:hybrid_graph} describes how retrieval fills the gaps (Appendix~\ref{app:citation_retrieval}). 


\subsection{Retrieval graph and learned edge selection}
\label{subsec:semantic_graph}

Reference edges do not exist for every document or every domain, and even where they exist they miss related documents that no author linked. We therefore also build a retrieval graph and, for web data, a learned scorer that scores a pair candidate.

\paragraph{Retrieval.}
Each document is embedded with Qwen3-Embedding-0.6B~\cite{qwen2025embedding} into $\mathbf e_d\in\mathbb R^{1024}$, and an approximate nearest-neighbor index over the corpus returns the top-$K$ documents by cosine similarity. Retrieval covers every document, but it favors near-duplicates and topically redundant pages: among top-3 cosine neighbors, 36.8\% of pairs are labeled high-overlap by the LLM judge (Table~\ref{tab:edge_quality_main}). Instruction prompts for the embedding model make little difference on web data, so the selection step, not the retriever, is where quality is decided (Appendix~\ref{app:mlp_details}).

\paragraph{Learned edge scorer.}
We train a multi-task MLP to predict the significance rubric from
embedding geometry. Its input concatenates the two embeddings with
their difference and product,
\begin{equation}
\mathbf x=[\mathbf e_s;\ \mathbf e_t;\ \mathbf e_s-\mathbf e_t;\ \mathbf e_s\odot\mathbf e_t]\in\mathbb R^{4096},
\end{equation}
and a shared trunk (4096$\to$512) feeds three classification heads for
D1, D2, and D3 and a regression head for the 0--5 score, which is the
quantity used for ranking (Appendix~\ref{app:mlp_details},
Figure~\ref{fig:mlp_arch}). Training labels come from Qwen3-32B (Appendix~\ref{app:mlp_details}). The D1/D2 decomposition is what lets the model learn
that high overlap with little added information should score low, the
failure mode cosine similarity cannot express. Scoring an edge at
graph-construction time is one forward pass over cached embeddings,
with no call to the embedding model or to an LLM, so re-ranking is
inexpensive relative to embedding the corpus: we rank at most 99
candidates per document and evaluate the top three.

\subsection{Hybrid graph}
\label{subsec:hybrid_graph}

For each document $d$ we pool its reference neighbors $N_{\mathrm{ref}}(d)$ and its retrieval neighbors $N_{\mathrm{knn}}(d)$ into one candidate list of at most 99 documents, score every candidate with the same MLP, and take the top three regardless of origin for the pair-level evaluation:
\begin{equation}
N_{\mathrm{hyb}}(d)=\operatorname*{Top3}_{n\in N_{\mathrm{ref}}(d)\cup N_{\mathrm{knn}}(d)} s(d,n).
\end{equation}
A hyperlinked page can be preferred to a retrieved one or the reverse; documents with no useful links receive retrieved neighbors, so coverage is complete. For \citeweave we rank with cosine similarity rather than the web-trained MLP: citations are already curated, and retrieval is used mainly to supply neighbors for papers without matched references.

\begin{table}[t]
\centering
\small
\setlength{\tabcolsep}{4pt}
\begin{tabular}{llrr}
\toprule
\textbf{Candidates} & \textbf{Selection} & \textbf{Score $\ge 3$} & \textbf{High overlap} \\
\midrule
Reference & none (all)  & 49.5 & 4.3 \\
Reference & cosine      & 58.3 & 11.0 \\
Reference & MLP         & 61.4 & 3.4 \\
\midrule
Retrieval & cosine      & 58.9 & 36.8 \\
Retrieval & MLP         & 77.9 & 13.7 \\
\midrule
Hybrid    & cosine      & 57.9 & 37.6 \\
Hybrid    & MLP         & \textbf{78.1} & 8.6 \\
\bottomrule
\end{tabular}
\caption{LLM-assessed quality of selected top-3 web pairs (\%). Score $\ge 3$: complementary or better under the 0--5 rubric. High overlap: fraction labeled D1:H. Full metrics in Appendix~\ref{app:mlp_eval}.}
\label{tab:edge_quality_main}
\end{table}

Table~\ref{tab:edge_quality_main} shows why pooling helps at the pair level. The MLP improves on cosine for every candidate source, by 3 points on reference candidates and by 19--20 points on retrieval and hybrid candidates, largely because it rejects the near-duplicates that cosine ranks first (high overlap falls from 36.8\% to 13.7\% on retrieval candidates). Adding reference candidates to the retrieval pool changes the complementary-or-better rate very little (77.9\% to 78.1\%) but lowers high overlap further, to 8.6\%. The benefit of the hybrid pool is therefore diversity at a fixed quality threshold rather than a higher hit rate. These are properties judged by the labeling LLM, not by humans; the downstream experiments in Section~\ref{sec:experiments} are the ultimate independent test.

\subsection{Linearization: graph tours}
\label{subsec:traversal}
We linearize the curated graph into sequences with a tour that visits each document exactly once, so that no document is repeated across constructed sequences and all source documents enter the chain pool. \icp formulates this as a maximum traveling-salesman problem and solves it greedily; we use the same greedy scheme and add a second ordering. The \textbf{path tour (DFS)} starts from an unvisited document, repeatedly moves to its highest-scored unvisited neighbor, and closes the chain when none remains before restarting elsewhere. It is greedy path extension with restarts rather than a backtracking depth-first search. The \textbf{neighborhood tour (BFS)} processes documents in score-ordered queue order from a seed, so that a document is followed by its neighbors, then by their neighbors. Each adjacent pair within a DFS chain follows a selected edge. BFS can place neighbors of the same document next to each other even when they share no selected edge. Both tours are given in Appendix~\ref{appendix:traversal}. 


\paragraph{Scale.}
Tours are sequential and cannot be run directly over hundreds of millions of nodes. We first split the graph into connected components, and then apply label propagation~\cite{Raghavan_2007} to break components larger than a few million nodes into smaller communities.\footnote{Connected components and label propagation run on GraphFrames~\cite{dave2016graphframes} over Amazon EMR, with the graph stored and queried in Amazon Neptune, so the full graph never has to fit in one machine's memory.} Edges cut by the second step are lost to the tour; the first step is exact. Partitions are toured in parallel and their chains concatenated. Partitioning and touring together took about one to two days per configuration.

\paragraph{Stitching.}
Documents in a chain are joined with the delimiter \texttt{\textbackslash n[A related document follows]\textbackslash n}, which outperformed a bare newline and an EOS token in small-scale ablations (Appendix~\ref{app:delimiter_ablation}). Each chain becomes one stitched document and then enters the length-stratified sampling of Section~\ref{subsec:setup} like any other document. On our \webweave the single-visit constraint yields chains covering all 593M documents exactly once, so no document is duplicated across constructed sequences. A seed-and-follow procedure can revisit popular hub documents across many sequences. Training draws 40B web tokens from the constructed chains and can sample a chain more than once (Appendix~\ref{appendix:data_mixture}).

\section{Experiments}
\label{sec:experiments}

We ask three empirical questions: \textbf{(1)} Which edge source produces the
best training data (Section~\ref{subsec:ablation_analysis})?
\textbf{(2)} Do the conclusions hold when both web and scientific data
are stitched and a different model family is trained
(Section~\ref{subsec:qwen_exp})? \textbf{(3)} What do the constructed
sequences look like to a long-context model
(Section~\ref{par:per_token_loss})?


\subsection{Setup}
\label{subsec:setup}

\paragraph{Training data.}
All runs continue pretraining on a 100B-token long-context mixture: 40\% web (DCLM, unstitched or stitched), 20\% code (files concatenated within repositories), 15\% instruction data, 10\% reasoning, mathematics and specialized domains, and 5\% each of scientific papers (arXiv, unstitched or stitched), books, and encyclopedic, news and forum text (Appendix~\ref{appendix:data_mixture}). Within each source we apply length-stratified sampling that raises the share of medium and long sequences without changing the source proportions. Runs differ only in how the web (and, in Section~\ref{subsec:qwen_exp}, arXiv) documents are stitched. Because stitching changes the available sequence lengths, the comparisons measure the effect of the construction pipeline as a whole, including longer sequences, not of graph topology in isolation.

\paragraph{Models.}
Ablations use Mistral-7B-v0.3~\cite{mistral}; transfer experiments use Qwen3-4B-Base and Qwen3-30B-A3B-Base, a 30B mixture-of-experts model with 3B active parameters~\cite{qwen3}. All models are extended to a 128K context with the RoPE base raised to $8\times10^6$ and position interpolation~\cite{positioninterp}. All runs are continued-pretraining (annealing) runs using the same
schedule: a linear warmup over 1000 steps, no constant phase, then a
cosine decay to a floor learning rate one tenth of the peak. Only the
peak differs by model family, $5\!\times\!10^{-6}$ for the Qwen3 models
and $3\!\times\!10^{-5}$ for Mistral-7B.


\paragraph{Benchmarks.}
At 32K and 128K we report HELMET~\cite{yen2024helmet} Retrieval-Augmented Generation (RAG) and In-Context
Learning (ICL), and
RULER~\cite{ruler} aggregate over its eight variants: single- and
multi-needle retrieval, multi-query and multi-value retrieval, common-
and frequent-word extraction, and variable tracking. Short-context aggregates cover four categories:
\textit{knowledge}$\rightarrow$
\{MMLU~\cite{hendrycks2021measuringmassivemultitasklanguage}\};
\textit{reasoning} $\rightarrow$ \{
BBH-CoT~\cite{suzgun2022challengingbigbenchtaskschainofthought},
GSM8K~\cite{cobbe2021trainingverifierssolvemath},
Minerva~\cite{minerva},
ARC-Challenge~\cite{clark2018thinksolvedquestionanswering},
and WinoGrande~\cite{sakaguchi2019winograndeadversarialwinogradschema}\};
\textit{reading comprehension} $\rightarrow$ \{RACE~\cite{race},
BoolQ~\cite{boolq}, OpenBookQA~\cite{openbook}\}; and
\textit{instruction following} $\rightarrow$ \{IF-Eval~\cite{ifeval}\}. Long-context numbers average three nearby checkpoints,
which reduces checkpoint noise but is not a seed-level variance
estimate; we therefore avoid reading differences below about one point.

\begin{table*}[t]
\centering
\small
\setlength{\tabcolsep}{3.5pt}
\begin{tabular}{llcccc|ccc|ccc}
\toprule
\multirow{2}{*}{} & \multirow{2}{*}{\textbf{Run}} &
\multicolumn{4}{c}{\textbf{Short context}} &
\multicolumn{3}{c}{\textbf{32K}} &
\multicolumn{3}{c}{\textbf{128K}} \\
& & \textbf{Know.} & \textbf{Reason.} & \textbf{Read.} & \textbf{IFEval} &
\textbf{RAG} & \textbf{ICL} & \textbf{RULER} &
\textbf{RAG} & \textbf{ICL} & \textbf{RULER} \\
\midrule
& Base model (no CPT)
    & 57.82 & 41.52 & 44.05 & 40.58
    & 41.40 & 58.35 & 69.07
    & -- & -- & -- \\

& Baseline (CPT, unstitched)
    & 56.55 & 43.17 & 47.57 & 41.58
    & 45.67 & 60.96 & 72.54
    & 35.90 & 71.88 & 68.92 \\
\midrule
\multirow{7}{*}{\rotatebox{90}{Web}}
& \refrnd
    & 56.99 & 45.82 & 48.52 & 42.47
    & 47.79 & 67.04 & 74.13
    & 39.03 & 77.96 & 69.56 \\
& \refcos
    & 57.26 & 46.85 & 48.94 & 43.40
    & 46.57 & 69.67 & 75.84
    & 40.43 & 78.42 & 71.38 \\
& \refmlp
    & 57.33 & 46.20 & 48.76 & 45.87
    & 49.05 & 69.09 & \textbf{79.43}
    & 41.27 & 79.56 & 73.56 \\
& \retrcos
    & 57.79 & 46.34 & 47.83 & 42.85
    & 46.94 & 68.53 & 73.81
    & 41.66 & 75.12 & 69.28 \\
& \retrmlp
    & 58.94 & \textbf{48.16} & 49.32 & 44.67
    & 47.63 & 71.93 & 76.65
    & 43.34 & 77.34 & 70.95 \\
& \hybdfs
    & 62.09 & 48.12 & 50.45 & 46.95
    & 51.26 & 72.86 & 75.88
    & \textbf{44.56} & \textbf{82.22} & \textbf{78.30} \\
& \hybbfs
    & \textbf{63.63} & 46.25 & \textbf{50.94} & \textbf{47.87}
    & \textbf{53.45} & \textbf{73.67} & 77.98
    & 41.74 & 81.43 & 70.61 \\
\midrule
\multirow{4}{*}{\rotatebox{90}{arXiv}}
& \citernd
    & 56.88 & 46.66 & 48.12 & 42.86
    & 46.43 & 64.38 & 73.54
    & 36.40 & 76.34 & 71.54 \\
& \citecos
    & 57.08 & 46.05 & 48.25 & 41.47
    & 46.88 & 65.55 & 74.12
    & 36.20 & 78.23 & 72.56 \\
& \citedfs
    & 59.43 & \textbf{47.67} & \textbf{49.12} & 45.30
    & \textbf{49.67} & \textbf{66.34} & \textbf{74.80}
    & \textbf{38.45} & \textbf{80.87} & \textbf{74.34} \\
& \citebfs
    & \textbf{60.78} & 46.69 & 48.27 & \textbf{45.51}
    & 48.79 & 66.28 & 74.40
    & 36.76 & 79.83 & 74.20 \\
\bottomrule
\end{tabular}
\caption{Mistral-7B-v0.3 before and after continued pretraining to 128K. The starting checkpoint has no 128K evaluation. The unstitched CPT baseline is shared. Web runs stitch only the DCLM portion of the mixture; arXiv runs stitch only the arXiv portion. Bold marks the best run per column within each group. Higher is better throughout.}
\label{tab:ablation_full}
\end{table*}

\subsection{Edge source, selection, and ordering}
\label{subsec:ablation_analysis}

Table~\ref{tab:ablation_full} compares seven web configurations that vary one design choice at a time. \refrnd uses hyperlink edges with random neighbor choice. \refcos ranks the same hyperlink candidates by cosine similarity and keeps three. \refmlp ranks the hyperlink candidates (up to 99, shortlisted by cosine when a document has more) with the MLP. \retrcos (the \icp{}-style Retr-Cos-DFS baseline~\cite{shi2023context}) and \retrmlp keep three of the same 99 retrieved candidates per document, ranked by cosine similarity and by the MLP, respectively. Both use the same path tour, training mixture, and CPT budget. \hybdfs pools hyperlink and retrieval candidates under the same 99-candidate budget, ranks them jointly, and linearizes with the path tour; \hybbfs uses the identical graph with the neighborhood tour. All non-hybrid runs use the path tour. The arXiv group mirrors this with random citations (\citernd), cosine-ranked citations (\citecos), and citation-plus-retrieval graphs under both tours.

\paragraph{Every stitched run beats the baseline.}
Even random hyperlink neighbors improve all six long-context measures over unstitched DCLM (for example, 128K RAG 35.90$\to$39.03). This is the same conclusion as \icp and \longpack, reached here with a corpus-wide graph rather than a sampled one.

\paragraph{Selection helps, and the learned scorer helps most where it matters.}
Cosine ranking over hyperlink candidates improves on random choice on every short-context aggregate and on ICL at both lengths. Replacing cosine with the MLP adds gains on IFEval (43.40$\to$45.87) and on RULER at 32K (75.84$\to$79.43) and 128K (71.38$\to$73.56), the tasks that most directly require locating information at a distance, while leaving knowledge, reasoning, and 32K ICL unchanged or slightly lower. On retrieval candidates, \retrmlp scores higher than \retrcos on all ten measures. The largest gains are 3.40 points on 32K ICL and 2.84 on 32K RULER.

\paragraph{Reference and retrieval edges have different strengths.}
Under the same scorer, retrieval candidates (\retrmlp) give higher knowledge and reasoning aggregates (58.94 versus 57.33; 48.16 versus 46.20) and higher 32K ICL, whereas hyperlink candidates (\refmlp) give higher 32K RAG and higher RULER at both lengths. At 128K, \retrmlp leads on RAG (43.34 versus 41.27). The pattern matches the pair-level picture: retrieval neighbors are topically tight, hyperlink neighbors are more varied but less consistently related, and neither is uniformly better.

\paragraph{Pooling both sources gives the broadest gains.}
\hybdfs has the best 128K results of any web run: 44.56 RAG, 82.22 ICL, and 78.30 RULER, which are 8.66, 10.34, and 9.38 points above the baseline and 1.2--4.7 points above the best single-source run on each measure. \hybbfs leads on knowledge (63.63), reading, IFEval, and on 32K RAG (53.45, 7.78 above the baseline) and ICL. The hybrid runs are not best everywhere: \refmlp keeps the highest 32K RULER (79.43) and \retrmlp edges out \hybdfs on reasoning by 0.04. But \hybdfs is the only run that exceeds every single-source run on all three 128K measures, and both hybrid runs raise MMLU over unstitched CPT (5.54 points for \hybdfs and 7.08 for \hybbfs), where no single-source run gains more than 2.4. The starting checkpoint scores 57.82 on MMLU, compared with 56.55 after unstitched CPT, so the gains over the starting checkpoint are 4.27 and 5.81 points, respectively.

\paragraph{Ordering interacts with context length.}
The two hybrid runs share a graph and differ only in the tour. The path tour is better on all three 128K measures (by 2.8, 0.8, and 7.7 points); the neighborhood tour is better on all three 32K measures and on three of four short-context aggregates. One could argue that long chains provide dependencies that span most of a 128K window, whereas star-shaped groups place related documents close together and resemble the multi-document layouts of 32K RAG and ICL tasks. We test whether this pattern survives a change of model family below.

\paragraph{Scientific text.}
The arXiv group shows the same ordering of outcomes at smaller magnitudes. \citedfs is best on all six long-context measures within the group and \citebfs on knowledge and IFEval. Ranking existing citations by cosine (\citecos) changes little relative to random citations, consistent with citations being cleaner than hyperlinks. 

\begin{table*}[t]
\centering
\small
\setlength{\tabcolsep}{3.5pt}
\begin{tabular}{llcccc|ccc|ccc}
\toprule
\multirow{2}{*}{\textbf{Model}} & \multirow{2}{*}{\textbf{Run}} &
\multicolumn{4}{c}{\textbf{Short context}} &
\multicolumn{3}{c}{\textbf{32K}} &
\multicolumn{3}{c}{\textbf{128K}} \\
& & \textbf{Know.} & \textbf{Reason.} & \textbf{Read.} & \textbf{IFEval} &
\textbf{RAG} & \textbf{ICL} & \textbf{RULER} &
\textbf{RAG} & \textbf{ICL} & \textbf{RULER} \\
\midrule
\multirow{4}{*}{\rotatebox{90}{4B}}
& Base model (no CPT)
    & 72.97 & 68.37 & 52.06 & 58.65
    & 26.13 & 54.78 & 79.52
    & -- & -- & -- \\
& CPT baseline
    & 70.10 & \textbf{69.37} & 47.79 & 59.78
    & 39.17 & 65.69 & 81.28
    & 35.61 & 73.88 & 66.74 \\
& \hybdfs
    & 72.54 & 69.12 & 49.33 & 60.83
    & \textbf{43.44} & 69.32 & 85.11
    & \textbf{39.50} & \textbf{78.80} & \textbf{69.17} \\
& \hybbfs
    & \textbf{72.69} & 68.45 & \textbf{51.45} & \textbf{61.28}
    & 42.32 & \textbf{72.34} & \textbf{86.43}
    & 38.56 & 76.49 & 66.45 \\
\midrule
\multirow{4}{*}{\rotatebox{90}{30B-A3B}}
& Base model (no CPT)
    & 81.01 & 75.18 & 52.04 & 59.57
    & 47.83 & 62.34 & 89.83
    & -- & -- & -- \\
& CPT baseline
    & 80.91 & 76.69 & 51.94 & 63.67
    & 48.83 & 68.50 & 89.45
    & 37.61 & 83.21 & 68.25 \\
& \hybdfs
    & 81.93 & 77.22 & \textbf{52.51} & 68.38
    & 51.06 & \textbf{74.32} & \textbf{91.48}
    & \textbf{44.80} & \textbf{86.48} & \textbf{72.02} \\
& \hybbfs
    & \textbf{82.04} & \textbf{77.45} & 51.77 & \textbf{68.66}
    & \textbf{52.34} & 74.19 & 90.29
    & 40.32 & 84.17 & 70.17 \\
\bottomrule
\end{tabular}
\caption{Qwen3-4B-Base and Qwen3-30B-A3B-Base with both the DCLM and arXiv portions of the mixture stitched. The base-model row is the released checkpoint without continued pretraining (CPT) and has no 128K evaluation. Bold marks the best CPT run per column within each model.}
\label{tab:qwen_combined}
\end{table*}

\subsection{Transfer to Qwen3 with both domains stitched}
\label{subsec:qwen_exp}

We next stitch both the web and the arXiv portions of the mixture with the hybrid graphs and train Qwen3-4B-Base and Qwen3-30B-A3B-Base (Table~\ref{tab:qwen_combined}). The relevant comparison is with the continued-pretraining (CPT) baseline, which uses the same mixture with unstitched documents; the released base model is shown only to indicate how much CPT itself moves the short-context aggregates.

\paragraph{Long context.}
\hybdfs improves all six long-context measures over the CPT baseline on both models. At 128K, Qwen3-4B gains 3.89 RAG, 4.92 ICL, and 2.43 RULER; Qwen3-30B-A3B gains 7.19, 3.27, and 3.77. At 32K the two orderings split the measures: on the 4B model \hybbfs leads ICL (72.34 versus 69.32) and RULER (86.43 versus 85.11) while \hybdfs leads RAG; on the 30B model \hybbfs leads RAG (52.34 versus 51.06) while \hybdfs leads ICL and RULER. The larger 128K RAG gain on the MoE model shows that the data remains useful for a stronger starting point; the two models differ in architecture as well as size, so we do not read this as a capacity-scaling law.

\paragraph{Ordering.}
The 128K side of the pattern from Section~\ref{subsec:ablation_analysis} replicates exactly: \hybdfs is above \hybbfs on all three 128K measures for both models (by 0.9--2.7 points on 4B and 1.9--4.5 on 30B-A3B). The 32K side is weaker than on Mistral, where \hybbfs led every 32K measure; here it leads two of three on one model and one of three on the other. We conclude that path tours should be preferred when the target is enabling longer context, and that the choice matters less at 32K. 

\paragraph{Short context.}
CPT on the unstitched mixture lowers Qwen3-4B knowledge from 72.97 to 70.10 and reading from 52.06 to 47.79; both hybrid runs recover most of the MMLU drop, and \hybbfs also recovers most of the reading drop (72.69 and 51.45, respectively), and both raise IFEval on both models, by about 5 points on 30B-A3B. There are exceptions: the reasoning aggregate of the 4B hybrid runs stays 0.3--0.9 below the CPT baseline, and \hybbfs slightly lowers 30B-A3B reading and 4B 128K RULER. Overall the stitched data does not cost short-context ability and often returns what CPT took away.

\subsection{Positional loss as a diagnostic}
\label{par:per_token_loss}

\begin{figure}[t]
    \centering
    \begin{subfigure}[b]{\columnwidth}
        \centering
        \includegraphics[width=\columnwidth]{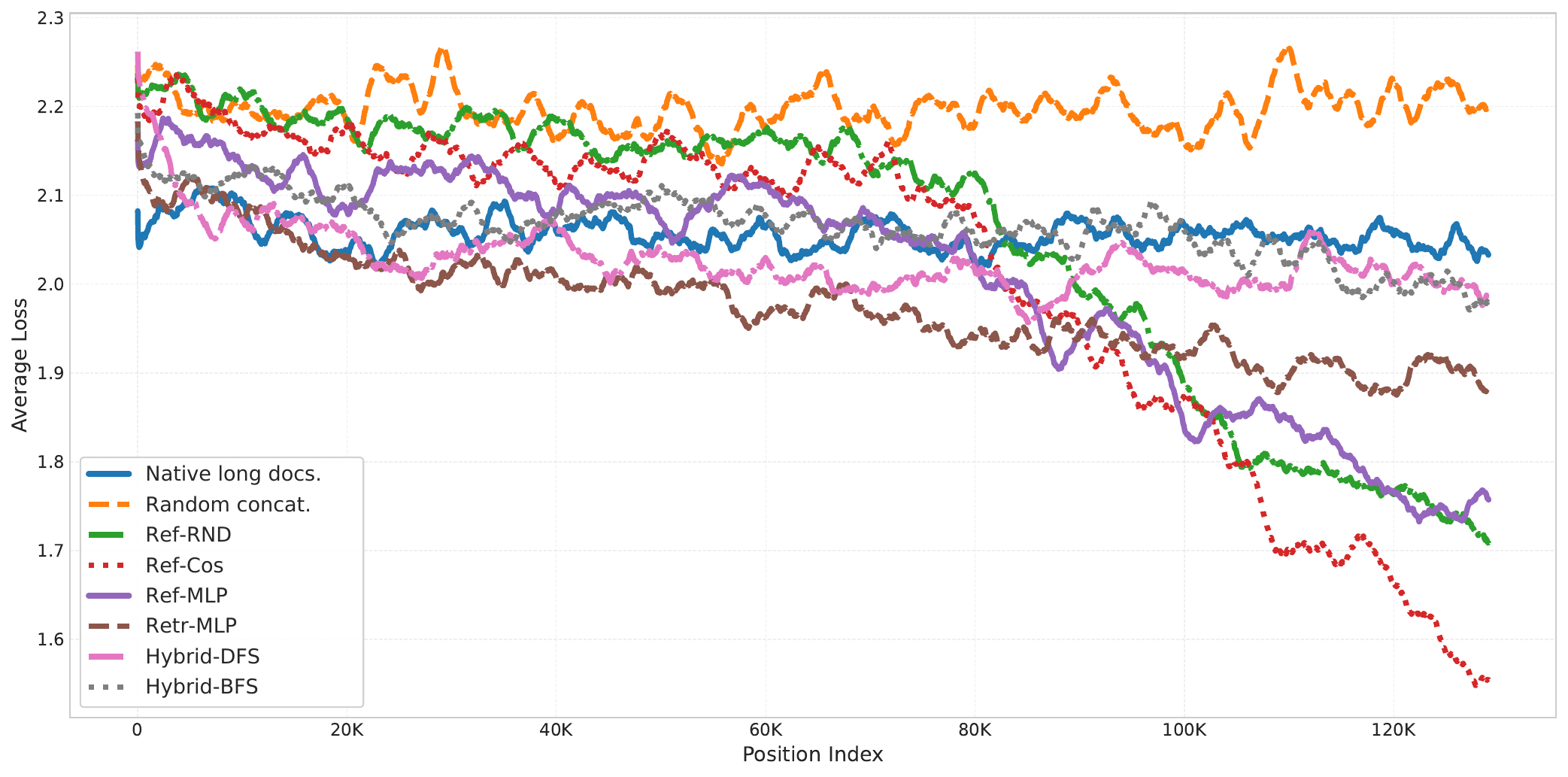}
        \caption{Web (DCLM).}
        \label{fig:sub1}
    \end{subfigure}
    \vspace{0.15cm}
    \begin{subfigure}[b]{\columnwidth}
        \centering
        \includegraphics[width=\columnwidth]{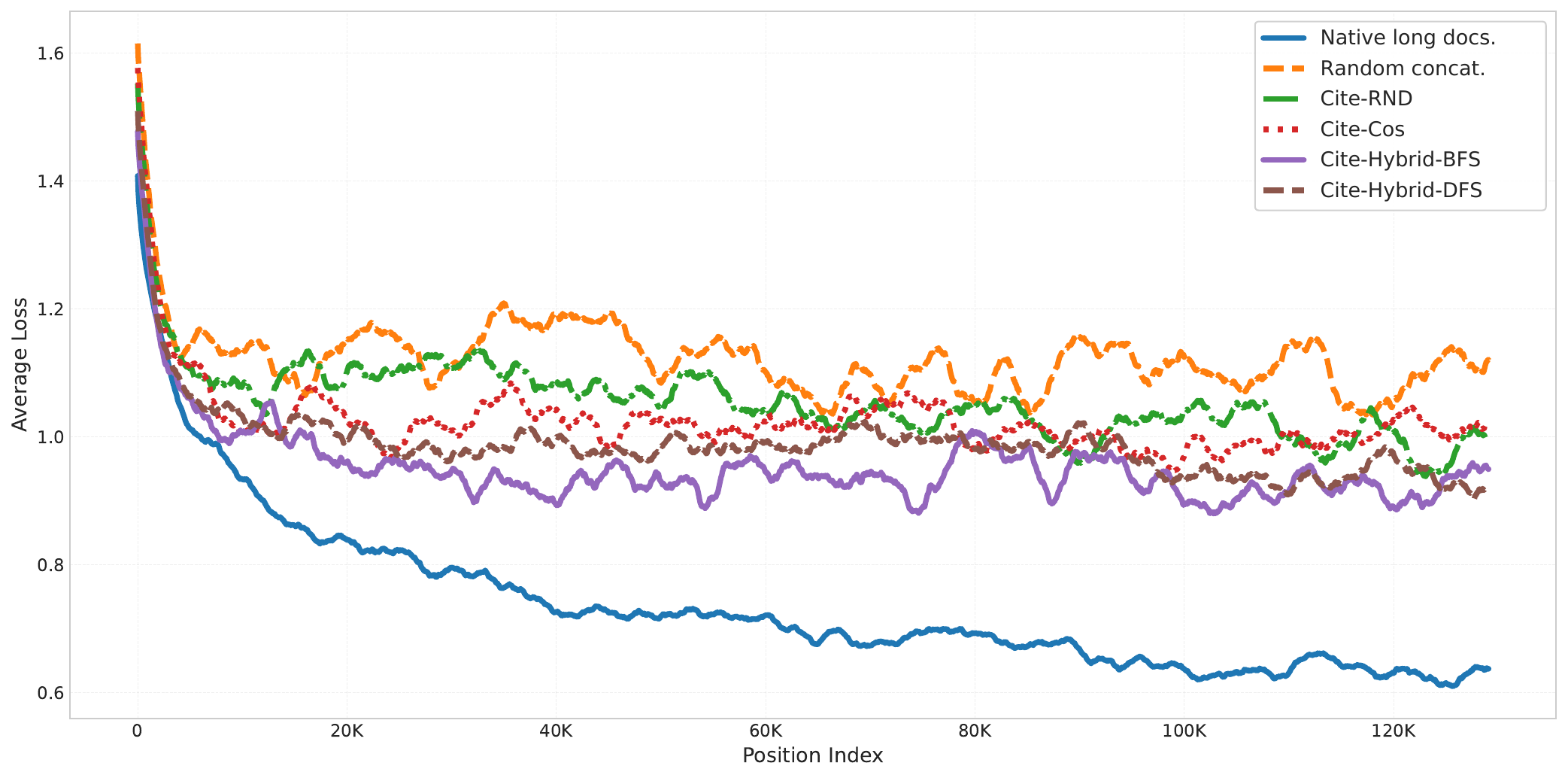}
        \caption{arXiv.}
        \label{fig:sub2}
    \end{subfigure}
    \caption{Mean next-token loss by position for sequences longer than 128K tokens. Hybrid curves stay closest to native long documents; single-source web curves drop beyond about 80K tokens.}
    \label{fig:per_token_loss}
\end{figure}

Using a context-extended evaluator, we plot mean next-token loss by position for sequences over 128K tokens from each configuration, alongside native long documents and random concatenations from the same corpus (Figure~\ref{fig:per_token_loss}). A level curve shows that later text remains about as hard to predict as earlier text, while a falling curve shows that later text becomes increasingly predictable.
We interpret these curves descriptively because unrelated documents can yield flat loss curves, and falling loss may reflect useful context or repetition.
LongPPL and LongFilter assess long-range dependence more directly~\cite{longppl,longfilter}.

On web data, the single-source configurations (\refrnd, \refcos, \retrmlp) show a marked drop in loss beyond roughly 80K tokens, whereas both hybrid configurations stay level and close to the native long-document curve. Given that hybrid selection lowers high-overlap pairs (Table~\ref{tab:edge_quality_main}), the most economical explanation is that single-source chains accumulate redundant material deep into the sequence and hybrid chains do so less; the downstream 128K results are consistent with this. On arXiv, the hybrid configuration again tracks the native curve most closely among stitched variants, but a sizable gap to native papers remains across the whole window. Long papers have internal structure (notation, recurring terminology, citations of their own earlier sections) that a chain of separate papers does not reproduce, and we leave closing this gap to future work.

\section{Conclusion}
\label{sec:conclusion}

We recovered the link structure of DCLM as a document-level graph, \ourmeth, and used it to study how long-context training data can be built at corpus scale. The main empirical result is that hyperlinks and retrieval are complementary sources of candidate edges: a learned scorer over their union selects pairs that are as often complementary as retrieval-only pairs but less often redundant, and training on the resulting chains gives the broadest long-context gains across three models and two domains. The choice of tour is not cosmetic: path tours are better at 128K and neighborhood tours are competitive at 32K. This might suggest path tours are better suited for longer context modeling. Each stage of the pipeline is bounded per document and parallel across partitions, which is what made the web scale experimentation feasible. Beyond sequence construction, a graph whose nodes are pretraining documents is a natural substrate for graph-based data selection, for studying how information propagates through a corpus, and for graph neural models over text collections.

\section*{Limitations}
\label{sec:limitations}

Our web training experiments use public web collections. URL normalization and graph partitioning discard some valid edges, and retrieval cannot guarantee a useful neighbor for every document. The edge scorer is trained and evaluated on labels from a single LLM judge. The 300-pair human audit covers only hyperlinks (Appendix~\ref{app:significance}). Our training comparisons evaluate the whole construction recipe, in which stitching also lengthens sequences, so they do not attribute gains to graph topology alone. We did not measure per-run length distributions after sampling, document exposure, repetition, truncation rates, or how often selected pairs share a training window. We also did not quantify how many edges partitioning cut or how this affected chain lengths. Each configuration was trained once; checkpoint averaging does not estimate seed variance, and differences of a point or less should not be over-read. Finally, the graph inherits the filtering decisions and the English-centric composition of DCLM.

\section*{Ethical Considerations}

We study how to organize existing documents for language model training.
The choice of which documents to include and group together can influence
which perspectives a model encounters. We apply privacy filters to the
web data used in this study. Placing related pages in the same training sequence can
still make personal details scattered across pages easier to connect. Researchers adapting this approach should
consider whose perspectives their sources represent and respect the terms
under which the material may be used or shared.

\bibliography{custom_rev1}

\clearpage
\appendix

\section{\webweave Resource Details}
\label{app:resource}
Document URLs and extracted links are mapped to a single canonical form before matching, so that the two sides of an edge are compared under identical rules. Normalization is standards-based (RFC~3986 scheme and host case, punycode hosts, default ports, dot segments) and then reduces the surface forms that commonly denote the same page in web crawls: the scheme and a leading \texttt{www.} are discarded, surrounding whitespace and trailing slashes are removed, fragments are dropped so that in-page anchors collapse onto their parent page, and a trailing page extension is removed. Unparseable strings are passed through rather than discarded, and query strings are retained, so pages distinguished only by parameters remain separate nodes. Link extraction upstream restricts candidates to anchors with non-empty text, discarding \texttt{mailto:}, \texttt{javascript:} and other non-HTTP schemes, and resolving relative hrefs against the page URL; self-loops and duplicate edges are removed when the graph is assembled. Some valid links still go unmatched because DCLM URLs and crawl links can differ after normalization.

\section{Hyperlink Type Annotation}
\label{app:link_annotation}

We sampled roughly 150k DCLM hyperlink pairs and assigned each a
connection type with Qwen3-32B~\cite{qwen3}. The judge sees both
documents and the anchor text of the link, is asked to treat the
relationship as symmetric, and returns a primary label, an optional
secondary label, and a confidence level for each; the distribution in
Table~\ref{tab:connection_types_full} is over primary labels. The
prompt is given below.

\begin{small}
\begin{verbatim}
You are analyzing the relationship between two
documents to determine which type(s) of
connection best describe their relationship.
Review the documents and classify their
relationship according to the framework below.

## INPUT:
**Document A:** {TEXT_A}
**Document B:** {TEXT_B}
**Anchor text:** Document A links to Document B
with "{ANCHOR}"

## RELATIONSHIP TYPES:

**NAVIGATIONAL**: Organizational hierarchy or
task-flow progression
- Document B is part of A's content organization
  OR continues a user task/workflow
- Signals: URL hierarchy, breadcrumbs, "Part X
  of Y", chapters, pagination, "Next step",
  forms, checkout flows, sequential procedures
- Key test: Does B represent a logical position
  within A's structure OR the next step in
  accomplishing a goal?

**SEMANTIC**: Topical or conceptual connection
- Document B expands, supports, or relates to
  A's ideas/topics
- Signals: Citations, shared terminology, topic
  overlap, references, related concepts,
  knowledge building
- Key test: Do they discuss related subjects or
  build on each other's ideas?

**EQUIVALENCE**: Same content, different
presentation
- Document B presents A's content in alternate
  format/language/platform/time
- Signals: Translations, PDF/HTML versions,
  mobile/desktop variants, "View as",
  "Download as", print versions
- Key test: Is the core content identical
  despite different packaging?

**AUTHORITY**: Credibility or endorsement
transfer
- Document A vouches for B's quality/
  trustworthiness OR vice versa
- Signals: Expert recommendations, curated
  lists, "Recommended by", editorial selection,
  quality endorsements
- Key test: Does the linking document lend
  credibility to the target?

**SOCIAL**: Community or interpersonal
connection
- Relationship based on people, networks, or
  community membership
- Signals: Author profiles, blogrolls,
  "Following", community links, collaborations,
  social networks
- Key test: Does the connection stem from
  social/personal relationships?

**COMMERCIAL**: Business or revenue relationship
- Connection involves financial, advertising,
  or business arrangements
- Signals: Affiliate codes, "Sponsored", ads,
  partner integrations, "Shop", tracking
  parameters
- Key test: Is there a commercial transaction
  or business agreement involved?

## Label Selection:
Provide a brief justification (2-3 sentences)
explaining the primary relationship, then output
labels in the specified format.

**Bidirectionality**: Assume the relationship is
symmetric (works equally A->B and B->A)

**Confidence levels**:
- high = clear, explicit signals
- medium = some ambiguity or mixed signals
- low = unclear or weak evidence

**Output format**:
<primary>[RELATIONSHIP_TYPE]</primary>
<primary_confidence>[high/medium/low]
</primary_confidence>
<secondary>[RELATIONSHIP_TYPE or none]
</secondary>
<secondary_confidence>[high/medium/low or none]
</secondary_confidence>
\end{verbatim}
\end{small}

Semantic links dominate, followed by navigational links that reflect
site structure. The boundary between the two is genuinely ambiguous,
since a category or index page is topically related to its targets and
structural at the same time, so the split between these two categories
should be read as approximate. Authority, social, and commercial links
are individually rare, in part because the judge sees only document
text and anchor text, and the signals the prompt lists for these
categories (affiliate codes, tracking parameters, sponsorship markers)
are largely stripped by the time a page enters a cleaned pretraining
corpus. The \emph{None / Other} row collects responses that did not
yield a parseable label from the six defined types. The same pairs were
scored for significance with the 0--5 rubric of
Appendix~\ref{app:significance}.

\begin{table}[h]
\centering\small
\begin{tabular}{lr}
\toprule
\textbf{Type} & \textbf{Share (\%)} \\
\midrule
Semantic     & 63.1 \\
Navigational & 26.8 \\
Equivalence  &  5.0 \\
Authority    &  0.6 \\
Social       &  2.4 \\
Commercial   &  1.5 \\
None / Other &  0.5 \\
\bottomrule
\end{tabular}
\caption{Connection-type distribution over roughly 150k DCLM hyperlink
pairs, annotated with Qwen3-32B. Shares are over primary labels.}
\label{tab:connection_types_full}
\end{table}

\section{Significance Annotation}
\label{app:significance}

We score a document pair for \emph{significance} by rating three
dimensions first and then assigning a score. Separating overlap
from value matters on web data: a rubric that simply accumulates
evidence of relatedness rewards near-duplicates, since two versions of
the same page share topic and treatment while adding nothing to each
other, and web link pools contain many such pairs (alternate versions,
navigational pages, boilerplate). The prompt is given below.

\begin{small}
\begin{verbatim}
Evaluate the relationship between two web
documents by rating three dimensions, then
assign a final significance score.

## STEP 1: Rate Three Dimensions

### D1: Content Overlap
- H = High: Most content is shared/duplicated
- M = Medium: Notable overlap but meaningful
      differences
- L = Low: Mostly distinct, topical connection

### D2: Information Value-Add
- H = High: Substantial distinct info from each
- M = Medium: Some additional info or angle
- L = Low: Reading both adds negligible new info

### D3: Structural Dependency
- N = None: Documents are independent
- W = Weak: One references or extends the other
- S = Strong: One cannot fulfill purpose without
      the other

## STEP 2: Assign Final Score (0-5)
| 0 | No Connection: unrelated topics
| 1 | Redundant: same/duplicate content
| 2 | Overlapping: same topic, largely redundant
| 3 | Complementary: genuinely distinct value
| 4 | Dependent: one builds on/extends the other
| 5 | Essential: cannot fulfill purpose alone
\end{verbatim}
\end{small}

High-D1/low-D2 pairs are intended to score at most 2 and
low-D1/high-D2 pairs at least 3, and the scale separates
``unrelated'' (0) from ``duplicate'' (1), a distinction that matters
because the two cases call for opposite treatment: one pair is
irrelevant, the other is redundant. Scores are assigned by
Qwen3-32B~\cite{qwen3}, and a pair counts as significant when it scores
3 or above, the point at which the rubric calls the two documents
complementary rather than redundant.

\paragraph{Label quality.}
Because the edge scorer is trained on these labels, we validated them
on an audit sample of 300 pairs drawn uniformly at random from the
annotated hyperlinks. Three of the authors independently annotated all 300
pairs under the rubric above, blind to the model labels and to each
other. Inter-annotator agreement on the binarized decision ($\ge 3$
versus $<3$) was 89\% with Fleiss' $\kappa=0.77$, and agreement on the
full 0--5 score was $\alpha=0.72$ by Krippendorff's $\alpha$ with an
ordinal distance metric. Disagreements were resolved by majority vote,
and we treat the resulting labels as the reference. Against this
reference, Qwen3-32B matches 81\% of binarized decisions
($\kappa=0.62$) and attains a Spearman correlation of
$0.67$ on the 0--5 score. Because selection depends only on the
binarized decision and the ranking it induces, agreement at the $\ge 3$
boundary is the quantity that matters.

In an exploratory check, we sampled 50 target documents with at least ten candidate predecessors in each of three rubric groups. For each target we varied the predecessor and scored the same target tokens. Relative to complementary predecessors (score 3), mean target-token loss was 0.11 lower with overlapping predecessors (score 2) and 0.08 lower with dependent or essential predecessors (scores 4--5). Repeated wording can also lower loss, so these averages leave open how much the model relies on information unique to its predecessor.

\section{Edge Scorer}
\label{app:mlp_details}

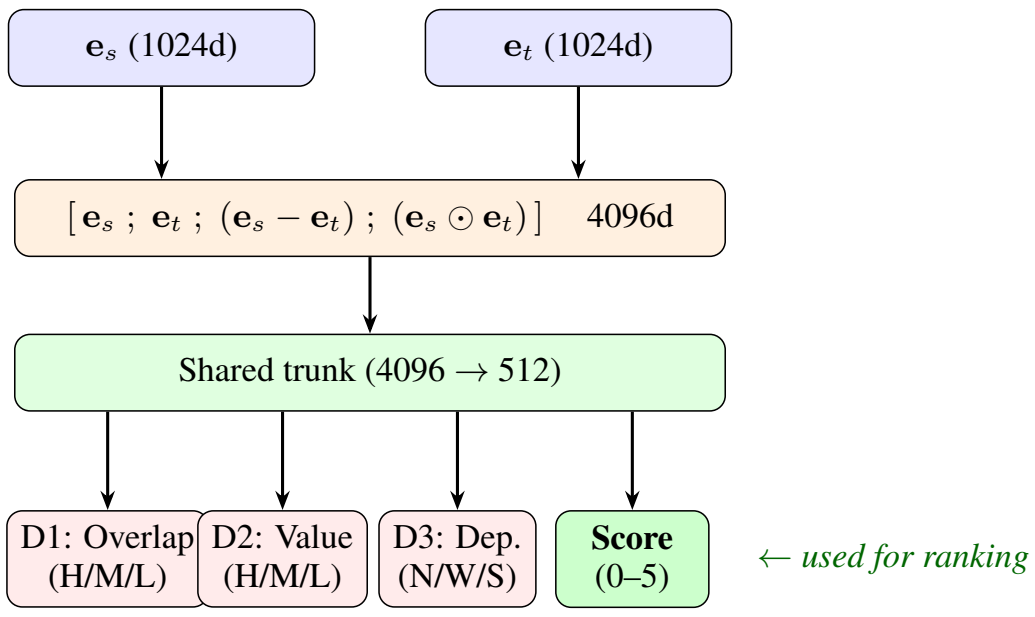
\begin{figure}[h]
\centering
\resizebox{0.9\columnwidth}{!}{%
\begin{tikzpicture}[
    node distance=0.5cm,
    block/.style={draw, rounded corners, minimum width=2.8cm, minimum height=0.7cm, font=\small, align=center},
    head/.style={draw, rounded corners, minimum width=1.4cm, minimum height=0.6cm, font=\small, align=center},
    arr/.style={-{Stealth[length=5pt]}, thick}
]
\node[block, fill=blue!10] (es) {$\mathbf{e}_s$ (1024d)};
\node[block, fill=blue!10, right=1.0cm of es] (et) {$\mathbf{e}_t$ (1024d)};
\node[block, fill=orange!12, below=1.2cm of $(es)!0.5!(et)$, minimum width=6.5cm] (features) {
$[\,\mathbf{e}_s \;;\; \mathbf{e}_t \;;\; (\mathbf{e}_s - \mathbf{e}_t) \;;\; (\mathbf{e}_s \odot \mathbf{e}_t)\,]$ \quad 4096d};
\draw[arr] (es.south) -- (features.north -| es.south);
\draw[arr] (et.south) -- (features.north -| et.south);
\node[block, fill=green!12, below=0.7cm of features, minimum width=6.5cm] (trunk) {Shared trunk (4096 $\to$ 512)};
\draw[arr] (features) -- (trunk);
\node[head, fill=red!8, below=0.9cm of trunk, xshift=-2.4cm] (d1) {D1: Overlap\\(H/M/L)};
\node[head, fill=red!8, below=0.9cm of trunk, xshift=-0.8cm] (d2) {D2: Value\\(H/M/L)};
\node[head, fill=red!8, below=0.9cm of trunk, xshift=0.8cm] (d3) {D3: Dep.\\(N/W/S)};
\node[head, fill=green!20, below=0.9cm of trunk, xshift=2.4cm] (score) {\textbf{Score}\\(0--5)};
\draw[arr] (trunk.south -| d1.north) -- (d1);
\draw[arr] (trunk.south -| d2.north) -- (d2);
\draw[arr] (trunk.south -| d3.north) -- (d3);
\draw[arr] (trunk.south -| score.north) -- (score);
\node[right=0.3cm of score, font=\small\itshape, text=green!40!black] {$\leftarrow$ used for ranking};
\end{tikzpicture}
}%
\caption{Edge scorer. Source and target embeddings are combined into a
4096-d feature vector; a shared trunk feeds three auxiliary
classification heads (D1--D3) and the 0--5 significance head used for
ranking.}
\label{fig:mlp_arch}
\end{figure}

\paragraph{Training.}
The scorer is trained on web pairs labeled with the 0--5 rubric of
Appendix~\ref{app:significance} by Qwen3-32B, split 80/10/10 by source
document so that pairs with the same source stay in one split. Targets and reversed pairs can occur across splits. The loss
sums cross-entropy on D1, D2, and D3 with weights 1.0, 1.5, and 1.0,
mean squared error on the score with weight 2.0, and a margin term with
weight 0.5, $\mathcal L_{\text{margin}}=\max(0,\,m-(\hat s_+-\hat
s_-))$ with $m=0.5$, which pushes the predicted scores of $\ge 3$ pairs
above those of $<3$ pairs. D2 carries the largest classification weight
because it is the dimension that separates overlap from value. Early
stopping uses precision at 50\% recall on the validation split, the
operating point relevant to top-3 selection.

\paragraph{Retrieval instructions for web data.}
For the retrieval stage we tried 17 instructions for Qwen3-Embedding-0.6B, aligned with the connection types of Appendix~\ref{app:link_annotation} (four significance-oriented, two topical, two structural, six for authority, social and commercial links, and three baselines including no instruction). In contrast with the citation setting, where \texttt{citation\_chain} is clearly best, web instructions differ little from one another and from no instruction. On web data the selection stage, not the retrieval instruction, determines pair quality.

\paragraph{Evaluation.}
\label{app:mlp_eval}
We evaluate top-3 selection from three candidate pools that correspond
to the runs of Table~\ref{tab:ablation_full}: hyperlink candidates only
(\refcos, \refmlp), retrieval candidates only (\retrcos, \retrmlp), and the
pooled candidates (\hybdfs and \hybbfs). The approximately 150k annotated hyperlink pairs and the additional retrieval pairs were sampled randomly from their respective pools and judged by Qwen3-32B under the same significance rubric. Pooled candidates come from their union. Annotation coverage for retrieval and pooled candidates was not measured. Metrics are computed on the
held-out test split, the 10\% of labeled pairs held out by source document, against the 0--5 labels of
Qwen3-32B: the fraction of selected pairs scoring $\ge 3$, the
fractions labeled D1:H (high overlap) and D2:H (high value-add), the
lift in the $\ge 3$ rate over the unselected hyperlink pool (49.5\%),
and MAP of the ranking against the $\ge 3$ label.
Table~\ref{tab:mlp_eval} reports the results.

\begin{table}[h]
\centering\small
\setlength{\tabcolsep}{2.5pt}
\resizebox{\columnwidth}{!}{%
\begin{tabular}{lllccccc}
\toprule
\textbf{Candidates} & \textbf{Selection} & \textbf{Run} & \textbf{$\ge$3\%} & \textbf{D1:H\%} & \textbf{D2:H\%} & \textbf{Lift} & \textbf{MAP} \\
\midrule
Hyperlink & Random-3 & -- & 49.5 &  4.3 & 29.7 & --  & 0.623 \\
Hyperlink & cosine top-3 & \refcos & 58.3 & 11.0 & 27.6 & +8.8 & 0.688 \\
Hyperlink & MLP top-3 & \refmlp & 61.4 &  3.4 & 32.7 & +11.9 & 0.714 \\
\midrule
Retrieval & cosine top-3 & \retrcos & 58.9 & 36.8 & 22.0 & +9.4 & 0.632 \\
Retrieval & MLP top-3 & \retrmlp & 77.9 & 13.7 & 37.4 & +28.4 & 0.850 \\
\midrule
Pooled & cosine top-3 & -- & 57.9 & 37.6 & 19.1 & +8.4 & 0.633 \\
Pooled & MLP top-3 & Hybrid & \textbf{78.1} & 8.6 & \textbf{38.6} & +28.6 & \textbf{0.857} \\
\bottomrule
\end{tabular}}
\caption{Pair-level evaluation of top-3 selection against LLM labels.
$\ge$3\%: complementary or better. D1:H\%: high overlap (lower is
better). D2:H\%: high value-add (higher is better). Lift is in
percentage points over the unselected hyperlink pool.}
\label{tab:mlp_eval}
\end{table}

Three points follow. First, the MLP beats cosine for every candidate
pool, by 3.1 points on hyperlinks and by 19.0 and 20.2 points on
retrieval and pooled candidates; the large gap on retrieval candidates
comes from rejecting near-duplicates, with D1:H falling from 36.8\% to
13.7\%. Second, the pooled candidates give the MLP its best selection:
the $\ge 3$ rate rises only from 77.9\% to 78.1\% relative to
retrieval-only, but D1:H falls from 13.7\% to 8.6\% and D2:H rises from
37.4\% to 38.6\%, so the hybrid pool buys diversity rather than a
higher hit rate. Third, the advantage of the MLP appears only under
aggressive selection: at top-9 on hyperlink candidates, MLP and cosine
give the same $\ge 3$ rate (52.8\%) because most of the pool is
retained either way. Top-3, the setting used for graph construction, is
where the scorer discriminates.

\section{Citation Retrieval Evaluation}
\label{app:citation_retrieval}

We evaluate how well embedding models recover a paper's Crossref
citations from the arXiv corpus, treating cited papers as relevant.
Qwen3-Embedding-0.6B reaches MAP 0.105 against 0.053 for
E5-large~\cite{e5_original}; E5 is trained with fixed
\texttt{query:}/\texttt{passage:} prefixes rather than task
instructions and is run in that configuration. We tested 13
instructions for Qwen3-Embedding, eleven asking for later work that
extends some aspect of the query paper, one stating the citation
relation without a direction (\texttt{citation\_chain}: ``retrieve
papers that are cited by the given paper or cites the query paper''),
and the empty instruction. They span 0.101--0.105 MAP, so instruction
choice matters far less than model choice.
\texttt{citation\_chain} is best and is used in all \citeweave
experiments, consistent with a target set built from each paper's own
reference list.

\begin{table}[h]
\centering
\resizebox{\columnwidth}{!}{%
\begin{tabular}{llrrrr}
\toprule
\textbf{Model} & \textbf{Instruction} & \textbf{MAP} & \textbf{NDCG} & \textbf{P@10} & \textbf{R@100} \\
\midrule
E5-large & none (prefixes) & 0.053 & 0.178 & 0.205 & 0.183 \\
\midrule
\multirow{3}{*}{Qwen3-Emb-0.6B}
 & \texttt{citation\_chain} & \textbf{0.105} & \textbf{0.291} & \textbf{0.352} & \textbf{0.281} \\
 & \texttt{forward\_impact} & 0.103 & 0.287 & 0.348 & 0.280 \\
 & \texttt{no\_instr}       & 0.101 & 0.285 & 0.341 & 0.277 \\
\bottomrule
\end{tabular}}
\caption{Citation recovery from the arXiv corpus. For Qwen3-Embedding
we report the two best instructions and the empty instruction.}
\label{tab:citation_matching}
\end{table}

\section{Graph Touring Algorithms}
\label{appendix:traversal}

Both tours visit every node of a partition exactly once and share a neighbor ranker that orders unvisited neighbors by edge score (random order for the RND configurations). Algorithm~\ref{alg:dfs} is the greedy path tour; it coincides with the greedy maximum-TSP heuristic of \icp~\cite{shi2023context} except that restarts pick a random rather than a minimum-degree unvisited node. Algorithm~\ref{alg:bfs} is the neighborhood tour. A chain ends when the path dead-ends (DFS) or the queue empties (BFS), and each chain becomes one stitched document. The single-visit constraint could be relaxed to let high-centrality documents appear in several chains; we did not explore this.

\begin{algorithm}[h]
\caption{Greedy path tour (DFS)}
\label{alg:dfs}
\begin{algorithmic}[1]
\Require Graph $G=(V,E)$, neighbor ranker \textsc{Next}
\Ensure List of chains $\mathcal T$
\State $\textit{visited}\leftarrow\emptyset$; $\mathcal T\leftarrow[\,]$
\While{$|\textit{visited}|<|V|$}
    \State $v\leftarrow\textsc{RandUnvisited}(V)$; $\textit{chain}\leftarrow[\,]$
    \While{$v\neq\texttt{null}$}
        \State $\textit{chain}.\textsc{Append}(v)$; $\textit{visited}.\textsc{Add}(v)$
        \State $N\leftarrow\{u:(v,u)\in E,\ u\notin\textit{visited}\}$
        \State $v\leftarrow\textsc{Next}(N)$ \Comment{best neighbor or \texttt{null}}
    \EndWhile
    \State $\mathcal T.\textsc{Append}(\textit{chain})$
\EndWhile
\State \Return $\mathcal T$
\end{algorithmic}
\end{algorithm}

\begin{algorithm}[h]
\caption{Neighborhood tour (BFS)}
\label{alg:bfs}
\begin{algorithmic}[1]
\Require Graph $G=(V,E)$, neighbor ranker \textsc{Rank}
\Ensure List of chains $\mathcal T$
\State $\textit{visited}\leftarrow\emptyset$; $\mathcal T\leftarrow[\,]$; $Q\leftarrow\textsc{Queue}()$
\While{$|\textit{visited}|<|V|$}
    \If{$Q.\textsc{Empty}()$}
        \State $Q.\textsc{Enqueue}(\textsc{RandUnvisited}(V))$; $\mathcal T.\textsc{Append}([\,])$
    \EndIf
    \State $v\leftarrow Q.\textsc{Dequeue}()$
    \If{$v\in\textit{visited}$} \textbf{continue} \EndIf
    \State $\mathcal T.\textsc{Last}().\textsc{Append}(v)$; $\textit{visited}.\textsc{Add}(v)$
    \State $N\leftarrow\{w:(v,w)\in E,\ w\notin\textit{visited}\}$
    \For{$u\in\textsc{Rank}(N)$} $Q.\textsc{Enqueue}(u)$ \EndFor
\EndWhile
\State \Return $\mathcal T$
\end{algorithmic}
\end{algorithm}

\section{Delimiter Ablation}
\label{app:delimiter_ablation}

Documents within a chain are joined with a natural-language delimiter. In the 8K compute-scaling setting, we compared three delimiters on hybrid data (Table~\ref{tab:delimiter_ablation}). The text delimiter ranked first on both the long-context and the general aggregates, and we use \texttt{\textbackslash n[A related document follows]\textbackslash n} throughout.

\begin{table}[h]
\centering\small
\begin{tabular}{lcc}
\toprule
\textbf{Delimiter} & \textbf{LC rank} & \textbf{General rank} \\
\midrule
Text delimiter & 1 & 1 \\
Newline only   & 2 & 2 \\
EOS token      & 3 & 3 \\
\bottomrule
\end{tabular}
\caption{Delimiter ablation ranks (lower is better) from 8K compute-scaling experiments.}
\label{tab:delimiter_ablation}
\end{table}

\section{Training Data Mixture}
\label{appendix:data_mixture}

\begin{table}[h]
\centering\small
\begin{tabular}{lc}
\toprule
\textbf{Domain} & \textbf{\%} \\
\midrule
Web (DCLM, unstitched or stitched)           & 40 \\
Code (repository-concatenated) & 20 \\
Instruction Fine-Tuning                              & 15 \\
Reasoning, Math, STEM, Specialized     & 10 \\
Scientific Papers (arXiv, unstitched or stitched) & 5 \\
Books and Textbooks                           & 5 \\
Encyclopedic, News, Forums                    & 5 \\
\bottomrule
\end{tabular}
\caption{Source proportions of the 100B-token long-context mixture.}
\label{tab:data_mixture}
\end{table}

Most tokens in a pretraining corpus sit in short documents, and uniform sampling reproduces that imbalance. Rather than up-sampling long sources globally, which changes the source mixture, we redistribute length within each source. The procedure needs only an initial threshold pair and two targets, adapts thresholds to each source, and tracks document reuse.

\paragraph{Choice of strategy.}
We compared per-source sampling with code up-sampling, global length up-sampling, and the ProLong recipe~\cite{gao2024prolong} in compute-scaling runs up to 2B parameters and in 7B and 13B context-extension runs. Per-source sampling gave the best trade-off between long-context gains and short-context regression: up-sampling long-skewed sources such as code and books biased content, and global up-sampling distorted the source mixture. In a controlled comparison against our reproduction of the ProLong recipe, our mixture improved the averaged general benchmarks by 8.16\% relative and HELMET RAG by 44\% and 28\% relative at 32K and 128K; HELMET ICL was mixed and NIAH was saturated for both.

\paragraph{Length buckets and adaptive thresholds.}
Within each source, documents are bucketed as short ($<T_1$ tokens), medium ($T_1$ to $T_2$), and long ($\ge T_2$). For 128K training the initial thresholds are $T_1^{(0)}=16{,}384\approx L/8$ and $T_2^{(0)}=65{,}536\approx L/2$. Let $\mathcal T_i$ be the token budget of source $s_i$ inherited from the upstream mixture. We search for source-specific thresholds satisfying (i) medium plus long buckets can supply at least $\alpha=0.67$ of $\mathcal T_i$, and (ii) neither of the two supplies less than $\beta=0.20$ of their combined allocation. Stage~1 halves $T_1$ (decay $\gamma=0.5$) until (i) holds; Stage~2 bisects $T_2$ until (ii) holds; each stage is capped at $K=20$ iterations. The search converges in a few iterations for almost all sources.

\paragraph{Sampling.}
Length-stratified sampling fills the long quota first, then medium, then short, targeting roughly equal token mass per bucket; sources that are naturally long keep their natural ratio, and any deficit is moved to the short bucket. Sources with internal strata (for example, multilingual web data with per-language ratios) are sampled proportionally within each bucket. Sources that are almost entirely short, for which the search collapses $T_1$ below a minimum, are sampled at random. A per-document usage counter prefers least-used documents across rounds. Note that this sampling stage can draw a stitched sequence more than once; the single-visit constraint of Section~\ref{subsec:traversal} applies to graph construction, not to training. Chains longer than 128K are truncated, so a document beyond the cutoff can contribute zero training tokens.

\section{Scaling-law Experiments}
\label{app:scaling_law_details}

\begin{figure}[h]
\centering
\begin{subfigure}[b]{0.48\columnwidth}
    \includegraphics[width=\linewidth]{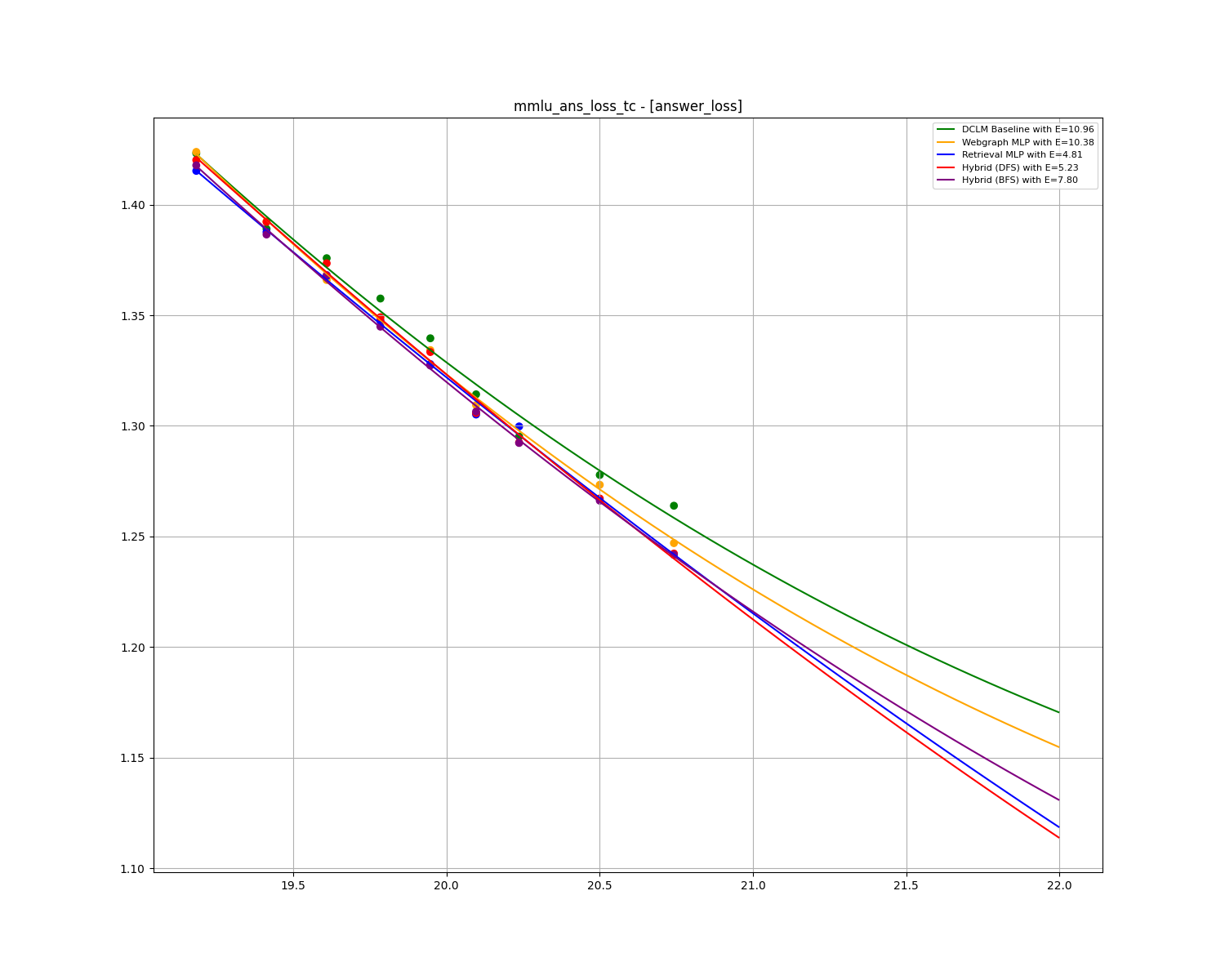}
    \caption{MMLU answer loss}
\end{subfigure}\hfill
\begin{subfigure}[b]{0.48\columnwidth}
    \includegraphics[width=\linewidth]{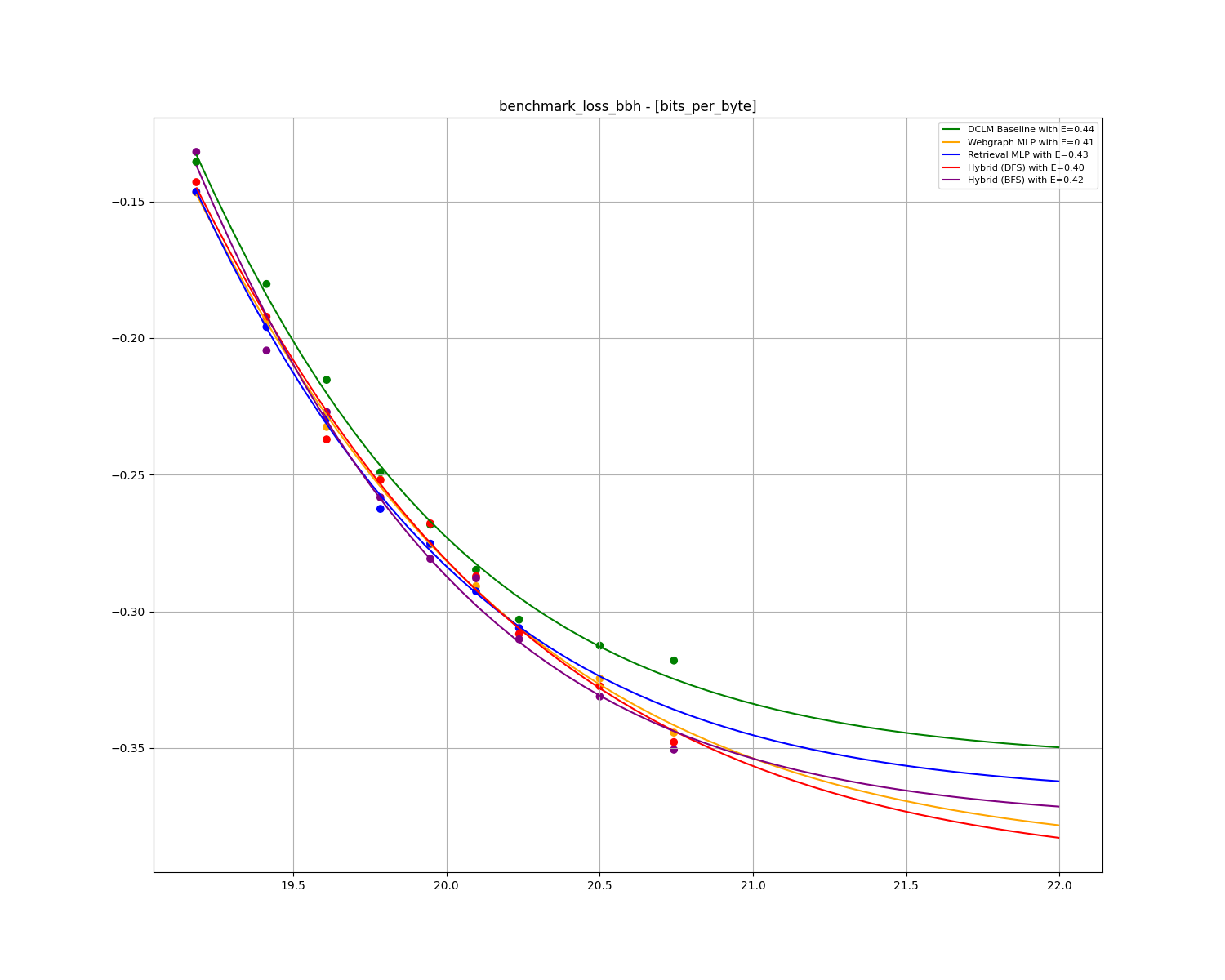}
    \caption{BBH benchmark loss}
\end{subfigure}
\vspace{0.15cm}
\begin{subfigure}[b]{0.48\columnwidth}
    \includegraphics[width=\linewidth]{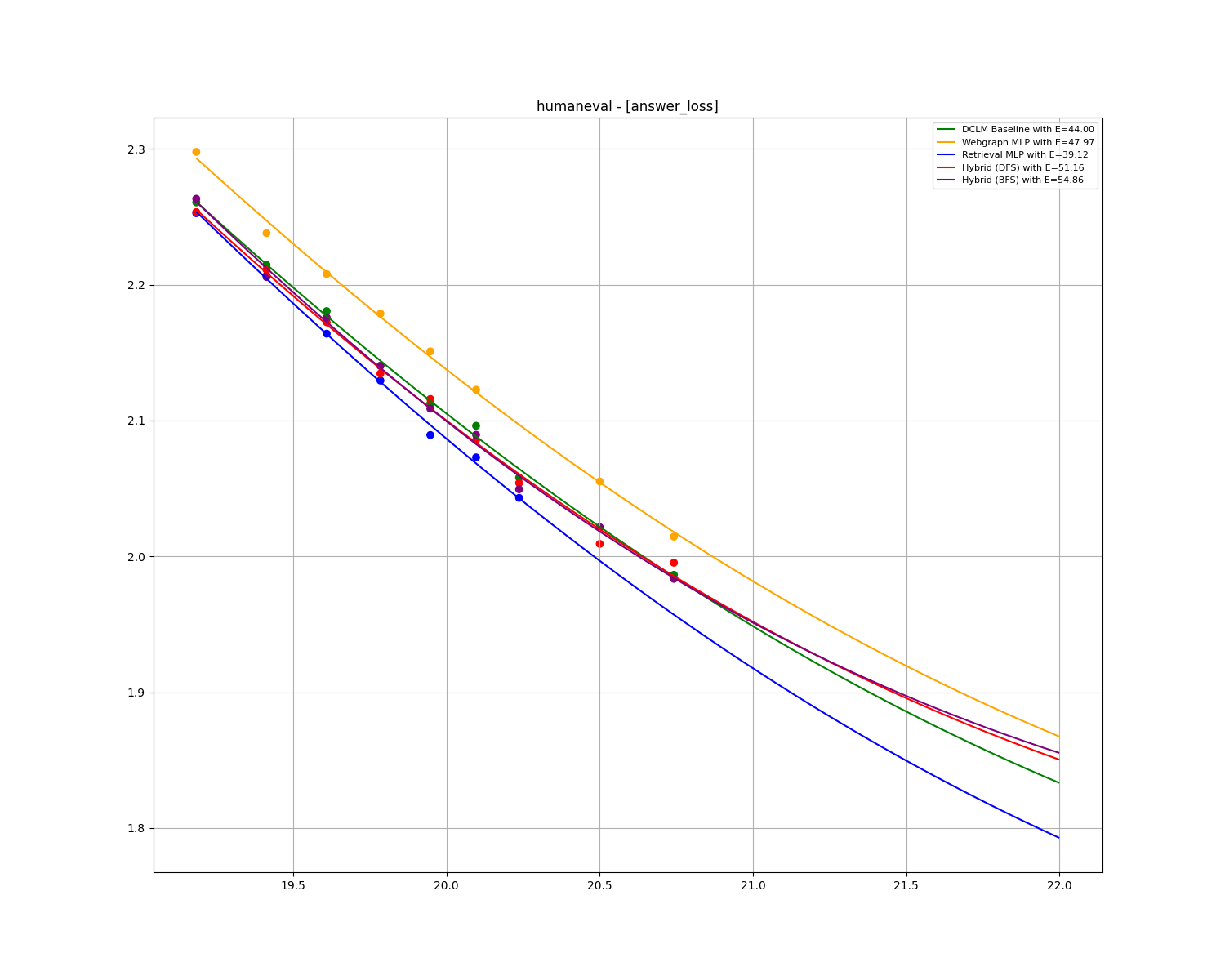}
    \caption{HumanEval answer loss}
\end{subfigure}\hfill
\begin{subfigure}[b]{0.48\columnwidth}
    \includegraphics[width=\linewidth]{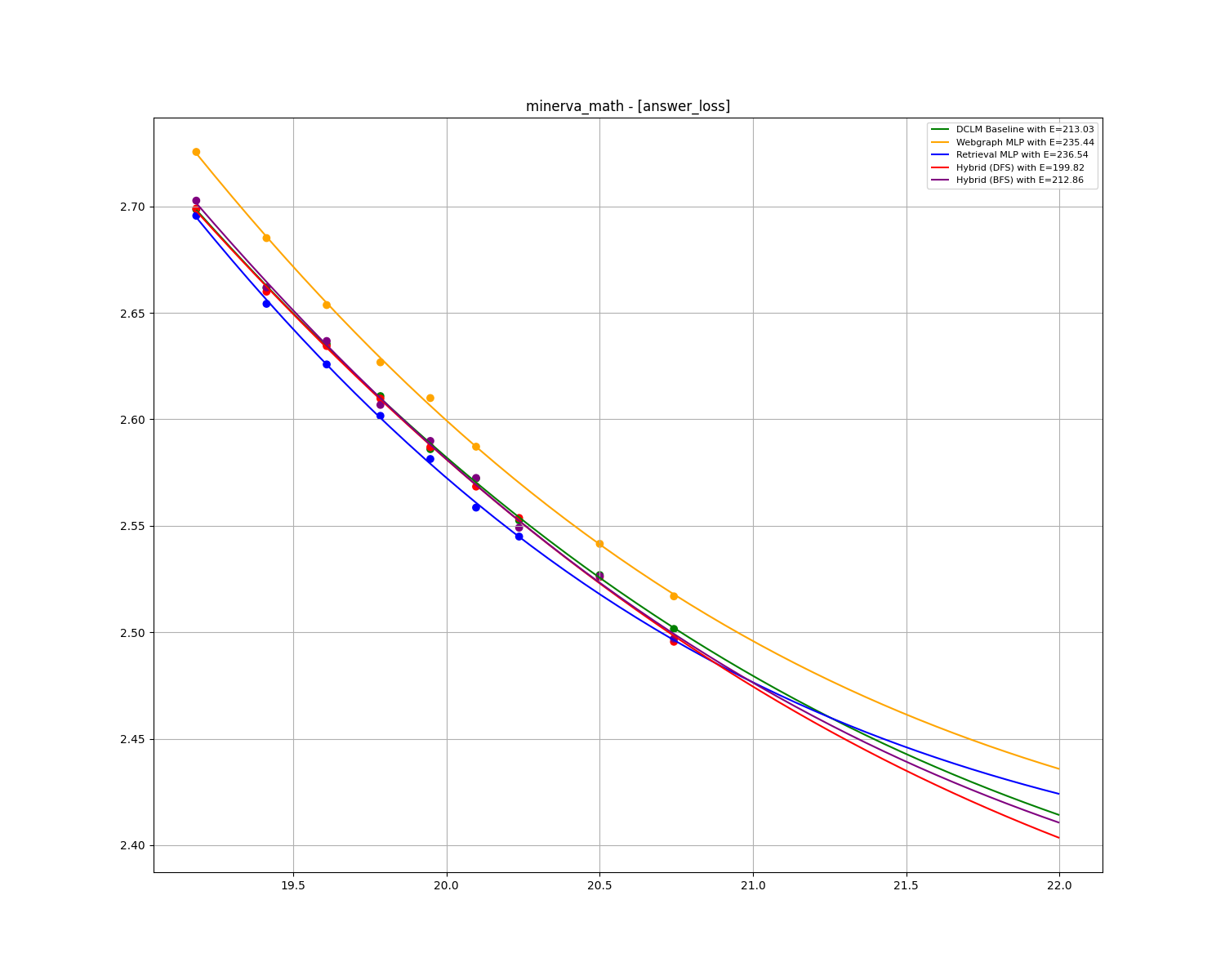}
    \caption{Minerva answer loss}
\end{subfigure}
\caption{Compute-scaling fits at 8K context. Lower is better.}
\label{fig:sl_results}
\end{figure}

We compared configurations with small models trained at five compute budgets from $1.5\times10^{19}$ to $8.9\times10^{19}$ FLOPs, at 8K context, using only DCLM or its stitched variants (no data mixture). We fit loss curves in compute and extrapolate to a target budget. Answer loss is reported for MMLU, GSM8K, HumanEval, and Minerva, and benchmark loss for BBH; lower is better. Table~\ref{tab:sl_summary} ranks the extrapolations and Figure~\ref{fig:sl_results} shows four of the fits. These runs use web text only and 8K contexts, so they speak to the general quality of stitched data rather than to 128K behavior.

\begin{table}[h]
\centering\small
\setlength{\tabcolsep}{2pt}
\resizebox{\columnwidth}{!}{%
\begin{tabular}{lccccc|c}
\toprule
\textbf{Config.} & \textbf{MMLU} & \textbf{BBH} & \textbf{GSM8K} & \textbf{HumanEval} & \textbf{Minerva} & \textbf{Mean} \\
\midrule
\hybdfs  & 2 & 2 & 2 & 4 & 1 & 2.2 \\
\hybbfs  & 4 & 1 & 5 & 5 & 5 & 4.0 \\
\retrmlp & 1 & 6 & 7 & 1 & 2 & 3.4 \\
\refcos  & 3 & 5 & 4 & 7 & 4 & 4.6 \\
\refmlp  & 5 & 4 & 6 & 3 & 6 & 4.8 \\
\refrnd  & 6 & 3 & 3 & 6 & 7 & 5.0 \\
Baseline & 7 & 7 & 1 & 2 & 3 & 4.0 \\
\bottomrule
\end{tabular}}
\caption{Ranks (1 = best) of extrapolated loss at the target budget in 8K compute-scaling runs.}
\label{tab:sl_summary}
\end{table}

The picture is task-dependent. All stitched configurations beat the baseline on BBH, where \hybbfs has the steepest curve, and on MMLU, where \retrmlp and \hybdfs lead. \retrmlp is best on HumanEval; since these runs contain no code, this is not a repository-file effect but a property of tightly related web pairs. The baseline is best on GSM8K and third on Minerva, so stitched data does not help arithmetic word problems in this regime. \hybdfs has the best mean rank and is never worse than fourth, which is why the hybrid configurations were carried forward.

\begin{figure}[h]
\centering
\begin{subfigure}[b]{0.48\columnwidth}\includegraphics[width=\linewidth]{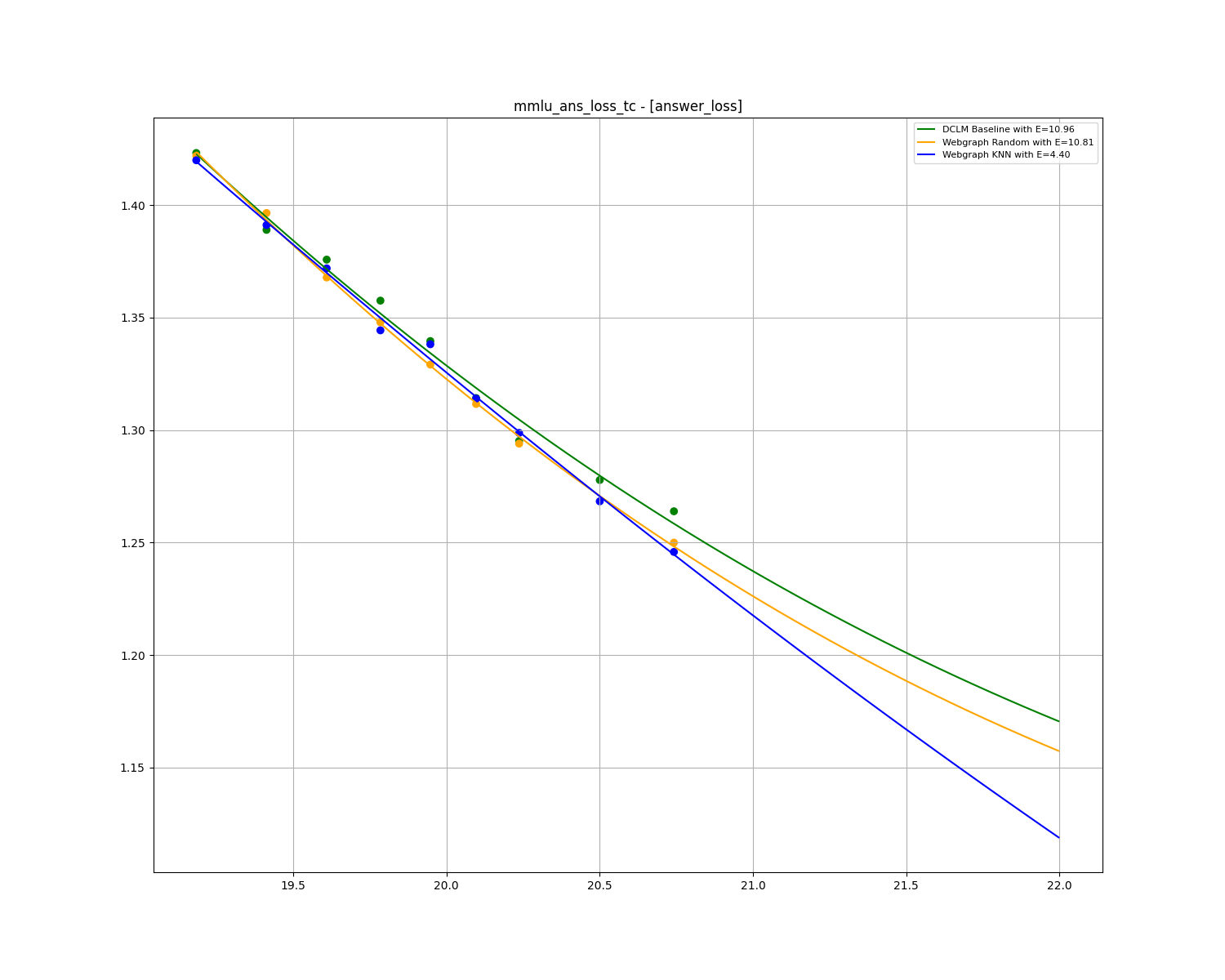}\end{subfigure}\hfill
\begin{subfigure}[b]{0.48\columnwidth}\includegraphics[width=\linewidth]{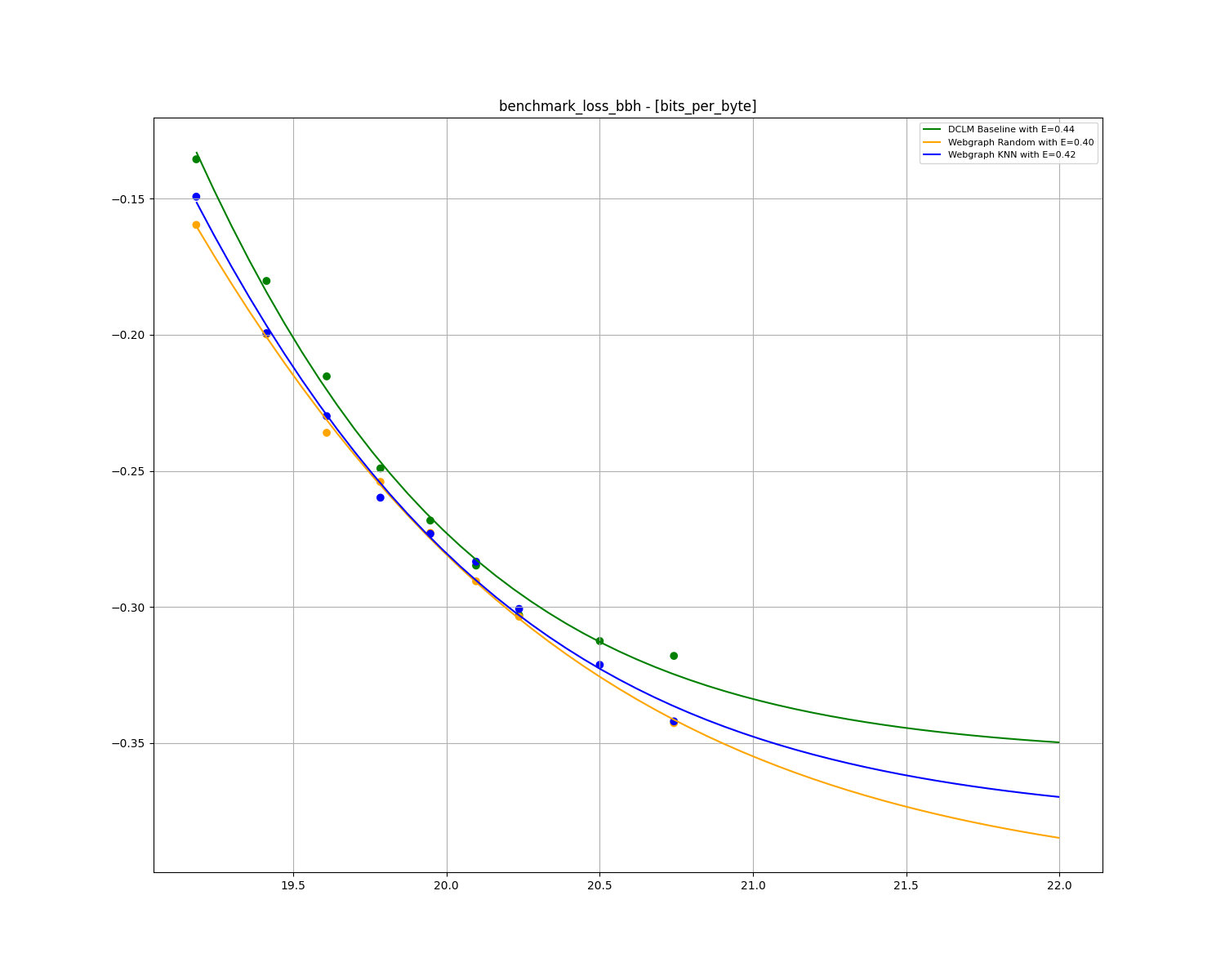}\end{subfigure}
\caption{\refrnd vs.\ \refcos.}
\label{fig:sl_comp1}
\end{figure}

\begin{figure}[h]
\centering
\begin{subfigure}[b]{0.48\columnwidth}\includegraphics[width=\linewidth]{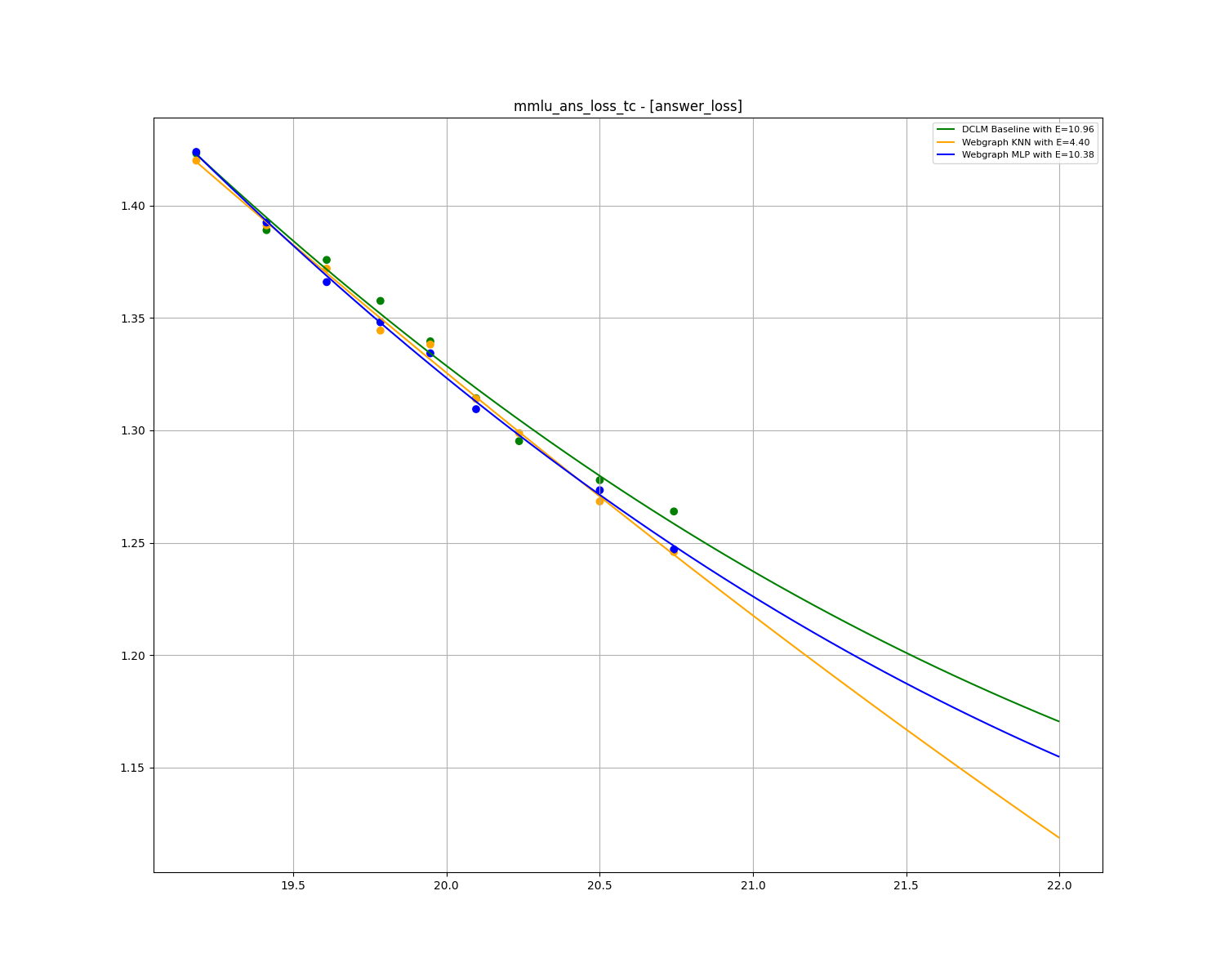}\end{subfigure}\hfill
\begin{subfigure}[b]{0.48\columnwidth}\includegraphics[width=\linewidth]{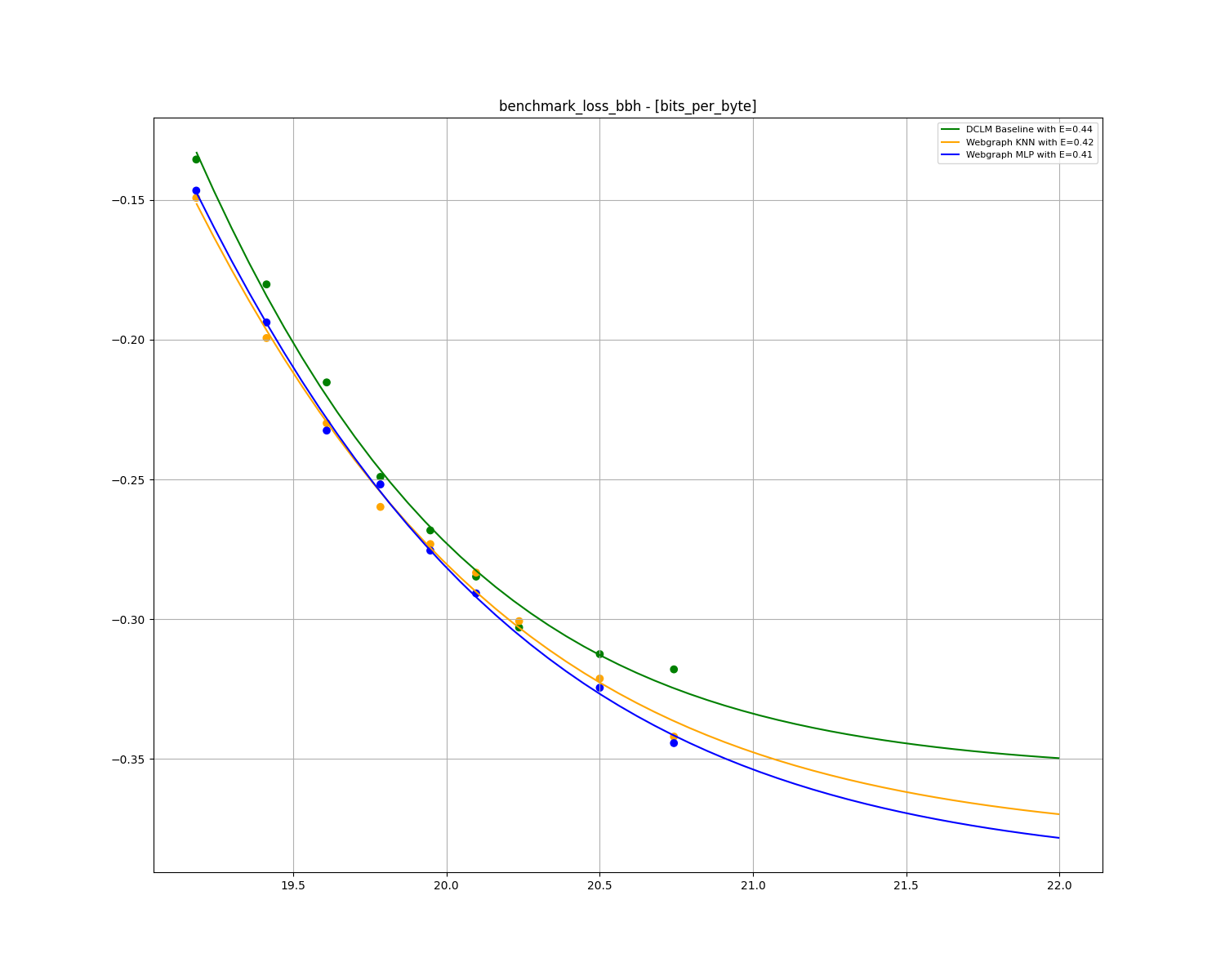}\end{subfigure}
\caption{\refcos vs.\ \refmlp.}
\label{fig:sl_comp2}
\end{figure}

\begin{figure}[h]
\centering
\begin{subfigure}[b]{0.48\columnwidth}\includegraphics[width=\linewidth]{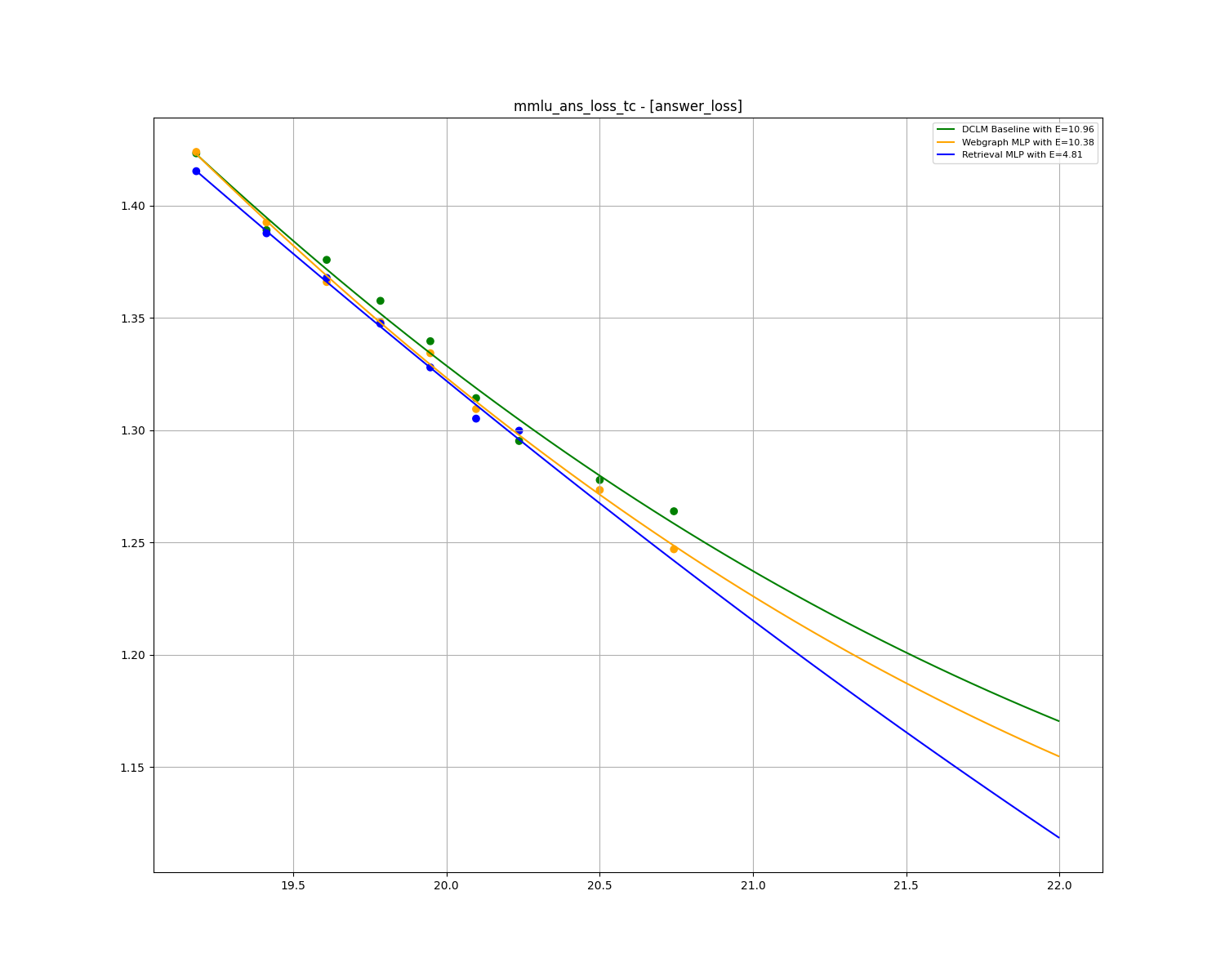}\end{subfigure}\hfill
\begin{subfigure}[b]{0.48\columnwidth}\includegraphics[width=\linewidth]{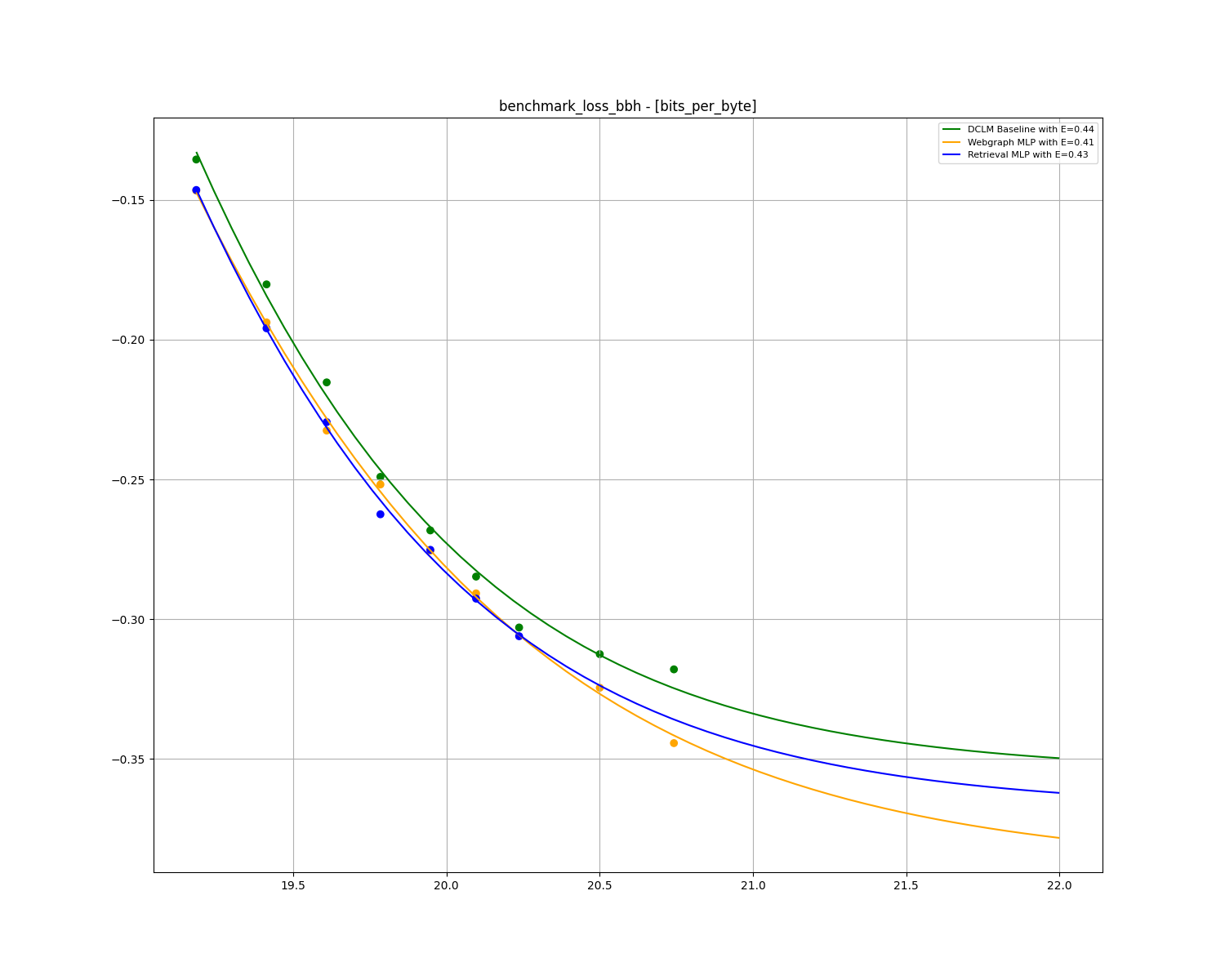}\end{subfigure}
\caption{\refmlp vs.\ \retrmlp (same scorer).}
\label{fig:sl_comp3}
\end{figure}

\begin{figure}[h]
\centering
\begin{subfigure}[b]{0.48\columnwidth}\includegraphics[width=\linewidth]{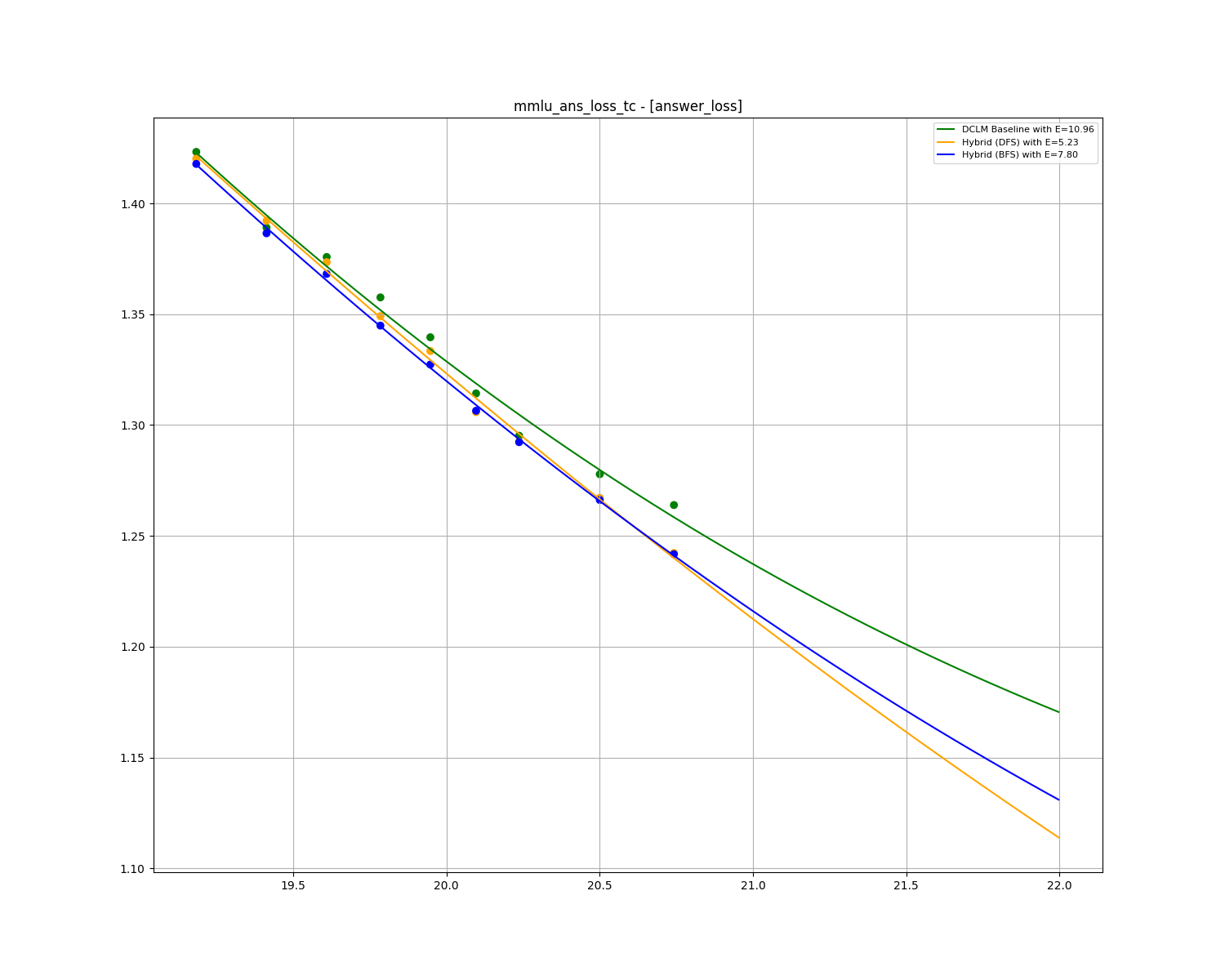}\end{subfigure}\hfill
\begin{subfigure}[b]{0.48\columnwidth}\includegraphics[width=\linewidth]{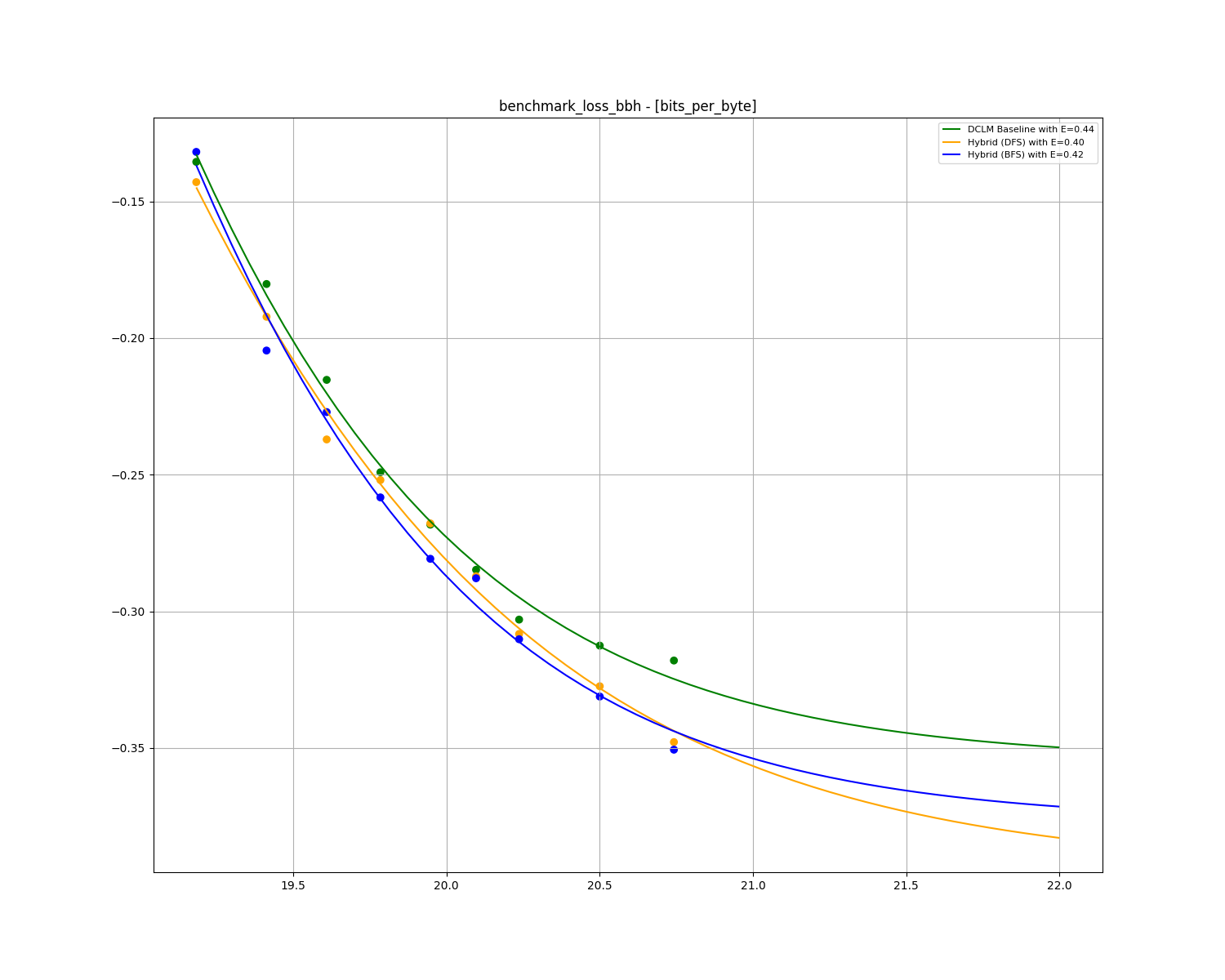}\end{subfigure}
\caption{\hybdfs vs.\ \hybbfs (same graph).}
\label{fig:sl_comp4}
\end{figure}

\paragraph{Pairwise comparisons.}
Figures~\ref{fig:sl_comp1}--\ref{fig:sl_comp4} isolate one decision each, on MMLU answer loss and BBH benchmark loss. (1)~\refrnd versus \refcos: cosine ranking of hyperlink neighbors gives a small, consistent MMLU improvement; on BBH both beat the baseline similarly, so even unranked hyperlinks help reasoning. (2)~\refcos versus \refmlp: the two are close on MMLU at the observed budgets, with cosine extrapolating slightly lower; on BBH both beat the baseline and the MLP is slightly better at the largest budgets. (3)~\refmlp versus \retrmlp: with the same scorer, retrieval candidates extrapolate lower on MMLU and hyperlink candidates slightly lower on BBH, the same complementarity seen in Table~\ref{tab:ablation_full}. (4)~\hybdfs versus \hybbfs: on the same graph, BFS is slightly better on BBH and DFS on MMLU; both are well below the baseline.


\end{document}